\documentclass[letterpaper]{article} 
\usepackage{aaai2027}  
\nocopyright
\usepackage[hyphens]{url}  
\usepackage{graphicx} 
\usepackage{natbib}  
\usepackage{caption} 
\usepackage{algorithm}
\usepackage{algorithmic}

\usepackage{newfloat}
\usepackage{listings}
\DeclareCaptionStyle{ruled}{labelfont=normalfont,labelsep=colon,strut=off} 
\floatstyle{ruled}
\newfloat{listing}{tb}{lst}{}
\floatname{listing}{Listing}

\usepackage{booktabs}

\usepackage[american]{babel}

\usepackage{natbib} 

\usepackage{mathtools} 
\usepackage{booktabs} 
\usepackage{tikz} 

\usepackage{url}
\usepackage{amsfonts}
\usepackage{amsmath}
\usepackage{amssymb}
\usepackage{amsthm}
\usepackage{nicefrac}
\usepackage{microtype}
\usepackage{graphicx}
\usepackage{subcaption}
\usepackage{multirow}
\usepackage{xcolor}
\usepackage{algorithm}
\usepackage{algorithmic}

\usepackage{xspace}
\usepackage[capitalise,nameinlink]{cleveref}

\newcommand{\dstm}{DS$^3$M\xspace}

\renewcommand{\Pr}{\mathbb{P}}

\graphicspath{
  {figures/}
}

\definecolor{linkcolor}{RGB}{83,83,182}

\begin{document}

\title{Regime-Aware Forecasting with Adaptive Conformal Prediction and Switch-Localization Uncertainty}

%
%
\author{
    Echo Diyun Lu\textsuperscript{\rm 1},
    Charles Findling\textsuperscript{\rm 2},
    Marianne Clausel\textsuperscript{\rm 1},\\
    Alessandro Leite\textsuperscript{\rm 3},
    Wei Gong\textsuperscript{\rm 2},
    Pierric Kersaudy\textsuperscript{\rm 2}
}

\affiliations{
    \textsuperscript{\rm 1}University of Lorraine, CNRS, France\\
    \textsuperscript{\rm 2}Pernod Ricard, Paris, France\\
    \textsuperscript{\rm 3}INSA Rouen Normandy, Rouen, France
}

\maketitle
\begingroup
\renewcommand{\thefootnote}{}
\footnotetext{\raggedright
Accepted at the AI4TS Workshop at AAAI 2027.
Code:\url{https://github.com/Echo0117/regime-switching-forecasting}.
}
\endgroup

\begin{abstract}
Time series with regime switches pose a coupled inference problem: abrupt changes degrade forecasting performance, destabilize predictive uncertainty, and make the locations of regime boundaries themselves uncertain. We introduce a unified regime-aware framework that addresses forecasting, latent regime discovery, predictive uncertainty quantification, and uncertainty in switch localization within a single analysis. The framework uses a deep switching state-space model (DS$^3$M) as its forecasting backbone because its discrete latent states jointly support nonlinear prediction and regime identification, rather than requiring a separate change-point detector. Its forecasts are combined with Aggregated Adaptive Conformal Inference (AgACI), which adapts online to changes in the residual distribution while aggregating multiple adaptation rates to avoid manual tuning. Moreover, predictive uncertainty does not directly quantify uncertainty in the locations of latent regime transitions. We therefore introduce a switch-localization uncertainty layer that extends uncertainty quantification beyond future observations to the estimated regime boundaries themselves. It constructs candidate sets for switch locations using Bayesian, conformal, bootstrap, and block-permutation procedures, allowing the uncertainty associated with each detected transition to be examined under different assumptions. We assess the resulting framework on six datasets and through controlled synthetic experiments covering forecasting accuracy, regime recovery, predictive-interval calibration, and switch localization. DS$^3$M provides competitive forecasts and interpretable latent regime structure, while AgACI yields narrow intervals among well-calibrated methods without manual rate selection. The switch-localization procedures further reveal when regime boundaries are precisely identified and when heterogeneous changes lead to substantial localization uncertainty. These results establish a unified approach for both prediction and uncertainty assessment in nonlinear regime-switching time series.
\end{abstract}

\section{Introduction}

Modern time series rarely follow a single stationary mechanism.
Electricity demand, mobility flows, physiological signals, and retail sales exhibit abrupt or gradual shifts driven by calendar effects, policy changes, behavioral shifts, and operational disruptions.
These \emph{regime changes} create two coupled challenges.
First, forecasting becomes harder as conditional dynamics can
change quickly~\cite{clements1998forecasting}.
Second, uncertainty quantification (UQ) becomes unreliable precisely when it
matters most: predictive intervals calibrated on past residuals tend to
under-cover during volatility surges and over-widen after volatility
drops~\cite{zaffran2022adaptive}.

In practice, users need a unified pipeline that detects regime changes,
forecasts accurately, and quantifies uncertainty in both future
observations and switch locations.

Most methods in the literature specialize in one of these components.
Dedicated change-point detectors~\cite{adams2007bayesian,killick2012optimal,truong2020selective}
can be good at locating structural breaks, but do not provide
calibrated predictive intervals.
Forecasting models~\cite{rangapuram2018deep,salinas2020deepar,li2019enhancing}
produce accurate point predictions, but often lack distribution-free
coverage guarantees under
nonstationarity~\cite{barber2023conformal}.
Conformal prediction methods~\cite{vovk2005algorithmic,shafer2008tutorial}
provide a principled, model-agnostic way to construct predictive
intervals, yet their performance in streaming nonstationary settings
depends on adaptation speed after a
change~\cite{zaffran2022adaptive,gibbs2024conformal}.

Rather than merely composing two existing methods, we build on DS$^3$M and AgACI to address two distinct uncertainty objects in regime-switching time series. 

\textbf{Core idea.} We refer to the resulting analysis framework as \textbf{RegimeUQ}. It combines:
DS$^3$M~\cite{xu2026deep} provides one-step forecasts and latent
discrete regimes, while AgACI~\cite{zaffran2022adaptive} calibrates
predictive uncertainty online by aggregating ACI experts with different
adaptation rates. We extend this pipeline with a switch-localization
layer that returns candidate sets for regime boundaries. This extension
is nontrivial because predictive and boundary uncertainty concern
different inferential targets, particularly under serial dependence and
data-dependent switch detection.The pipeline is designed so that no single competitor is
required to solve all three tasks simultaneously. Instead, on each
task we compare against specialized baselines, and show that the
combined pipeline is consistently competitive.

\textbf{Contributions.}
(1)~We develop  \textbf{RegimeUQ}, a unified regime-aware analysis framework that jointly addresses
nonlinear forecasting, latent regime discovery, predictive uncertainty,
and uncertainty in regime boundaries.
(2)~We evaluate adaptive conformal calibration on forecast-residual streams from regime-switching time series using global empirical coverage and median interval length around known or inferred regime boundaries, across real and controlled datasets.
(3)~We introduce a residual-based switch-localization uncertainty layer that converts DS$^3$M boundary estimates into candidate sets and extends the localization analysis to serially dependent forecast residuals.


\section{Related Work}
\label{sec:related}

We review regime-aware forecasting, change-point detection, and
distribution-free uncertainty quantification.

\textbf{Regime-switching and deep state-space models.}
The Markov-switching framework introduced
by~\citet{hamilton1989new} remains the classical approach to modeling
abrupt changes in time-series dynamics.  Linear switching state-space
models (SLDS) extend this idea to latent-variable
settings~\citep{ghahramani2000variational,fox2008nonparametric}, while
deep variants replace linear dynamics with neural
networks.  \citet{krishnan2017deep} and \citet{fraccaro2017disentangled}
introduced deep state-space models with continuous latent variables
but no discrete regime structure.  Subsequent work added discrete
switching:
SNLDS~\citep{dong2020collapsed} uses amortized variational inference
for switching nonlinear dynamical systems, and
DSARF~\citep{farnoosh2021deep} factors switching dynamics into
low-rank components.
Separately, structured state-space sequence
models such as S4~\citep{gu2022efficiently} achieve strong forecasting
through parameterized linear recurrences but do not model discrete
regime switches.
We adopt DS$^3$M as our base forecaster precisely because it provides
both competitive point predictions and a latent regime variable that
we exploit for change-point discovery and switch-aligned evaluation.

\textbf{Change-point detection.}
Offline methods search for an optimal segmentation of an observed
sequence.  Pruned Exact Linear Time (PELT)~\citep{killick2012optimal}
and its variants in the ruptures
library~\citep{truong2020selective} are widely used due to their
computational efficiency and flexibility in cost functions.
Bayesian Online Changepoint Detection
(BOCPD)~\citep{adams2007bayesian} provides a probabilistic,
sequential alternative that maintains a run-length distribution.
These methods operate directly on the observed signal and are agnostic
to the forecasting model.
In contrast, our pipeline obtains change points as a byproduct of
DS$^3$M's latent regime inference during training, requiring no
separate detection step. 

\textbf{Conformal prediction for time series.}
Conformal prediction constructs distribution-free prediction sets with
finite-sample coverage guarantees under
exchangeability~\citep{vovk2005algorithmic,shafer2008tutorial}.
Split (inductive) conformal prediction~\citep{lei2018distribution}
scales to modern predictors but requires a held-out calibration set
drawn from the same distribution as the test data---an assumption
violated under regime switching.
Conformalized quantile regression
(CQR)~\citep{romano2019conformalized} produces locally adaptive
intervals by calibrating quantile-regression residuals, yet still
assumes exchangeability between calibration and test points. For time series, \citet{xu2021conformal} introduced EnbPI, which wraps
around bootstrap ensemble predictors and provides approximate coverage
under stationarity and strong mixing.
\citet{barber2023conformal} generalized conformal prediction beyond
exchangeability via weighted quantiles, establishing a theoretical
foundation for distribution-shifted settings.
Building on this, Adaptive Conformal Inference
(ACI)~\citep{gibbscandes2021} adjusts the miscoverage level online so
that long-run coverage is guaranteed regardless of the data-generating
process; however, its performance is sensitive to the choice of
learning rate~$\gamma$.
\citet{zaffran2022adaptive} proposed Aggregated ACI (AgACI), which
removes this sensitivity by running multiple ACI instances with
different~$\gamma$ values and combining them via Bernstein Online
Aggregation (BOA). ~\citet{dutot2024adaptive} further evaluated adaptive
conformal and online-aggregation strategies in a highly nonstationary
electricity-price forecasting setting and introduced horizon-aligned
sequential conformal calibration, while retaining the original AgACI
aggregation mechanism. CPTC~\citep{sun2025conformal} integrates regime predictions into conformal calibration,
whereas our predictive calibration remains independent of inferred boundaries, and we add a separate structural-UQ
layer to quantify boundary-location uncertainty.



Existing work typically separates predictive and structural
uncertainty. Our framework connects them: DS$^3$M estimates forecasts
and regime boundaries, AgACI calibrates predictive uncertainty, and a
dependence-aware localization layer quantifies boundary uncertainty. The methodological contribution therefore lies in extending uncertainty quantification from the forecast stream to the inferred regime structure, together with dependence-aware localization procedures and a unified evaluation of predictive and structural uncertainty.
\section{Background and Problem Formulation}
\label{sec:background}
\subsection{Regime-Switching Time Series}
We consider a time series $\{y_t\}_{t\ge 1}$ generated by latent
regime-switching dynamics~\citep{hamilton1989new}.
A generic formulation uses a discrete regime variable
$d_t \in \{1,\dots,K\}$ and a continuous latent state $z_t$:
The regime and latent dynamics are
\begin{align} d_t \mid d_{t-1} &\sim \mathrm{Cat}\!\bigl(\mathbf{A}_{d_{t-1},:}\bigr), \label{eq:regime_trans} \\ z_t &= f_{d_t}(z_{t-1},\, h_t) + \eta_t, \label{eq:state_trans} \\ y_t &= g_{d_t}(z_t,\, h_t) + \epsilon_t, \label{eq:emission} \end{align}
where $\mathbf{A}\in\mathbb{R}^{K\times K}$ is a row-stochastic
transition matrix, $f_{d_t}$ and $g_{d_t}$ are regime-specific
dynamics and emission mappings (parameterized by neural networks in
DS$^3$M~\citep{xu2026deep}), $h_t$ is the hidden state of an RNN that
summarizes $y_{1:t-1}$, and $\eta_t,\epsilon_t$ are process and
observation noise.
Regime changes induce shifts in the conditional distribution
$p(y_t \mid y_{1:t-1})$ and, crucially for uncertainty quantification,
in the distribution of residuals $y_t-\hat{y}_t$ produced by any
forecaster.


\subsection{Prediction Intervals and Coverage Metrics}
A one-step predictive interval
$\hat{C}_t=[\underline{C}_t,\overline{C}_t]$ aims to satisfy marginal
coverage
\begin{equation}
    \frac{1}{T}\sum_{t=1}^{T}
      \mathbb{I}\{y_t \in \hat{C}_t\}
      \;\ge\; 1-\alpha,
    \label{eq:marginal_cov}
\end{equation}
while remaining as narrow as possible, measured by median interval
length
$\mathrm{Med}_{t}(\overline{C}_t-\underline{C}_t)$ over the test
horizon.

\paragraph{Switch-location uncertainty.}
Predictive coverage does not quantify uncertainty about where a regime
transition occurred. For a local window containing an unknown boundary
$\tau^\star$ and an admissible candidate domain $\mathcal{T}$, a switch-localization procedure returns
$C^{\mathrm{loc}}_{1-\alpha}\subseteq\mathcal{T}$.
When $\tau^\star$ is known, we evaluate localization coverage
$\Pr\{\tau^\star\in C^{\mathrm{loc}}_{1-\alpha}\}$ and efficiency
$|C^{\mathrm{loc}}_{1-\alpha}|$
These quantities are distinct from
predictive coverage near a switch: the former quantify uncertainty in
the boundary location, whereas the latter assess whether prediction
intervals remain calibrated around that boundary.



\subsection{Split Conformal Prediction and Its Limitations}
\label{sec:split_cp}
Given point forecasts $\hat{y}_t$ and nonconformity scores
$s_i = |y_i - \hat{y}_i|$ computed on a calibration set
$\mathcal{D}_{\mathrm{cal}}$, split (inductive) conformal
prediction~\citep{vovk2005algorithmic,lei2018distribution} constructs
symmetric prediction intervals
\begin{equation}
    \hat{C}_t
    =
    \left[
        \hat{y}_t - \hat{Q}_{1-\alpha},
        \hat{y}_t + \hat{Q}_{1-\alpha}
    \right],
    \label{eq:split_cp}
\end{equation}
where $\hat{Q}_{1-\alpha}$ is the $k$-th order statistic of
$\{s_i\}_{i\in\mathcal{D}_{\mathrm{cal}}}$, with
\begin{equation}
    k
    =
    \left\lceil
        (|\mathcal{D}_{\mathrm{cal}}|+1)(1-\alpha)
    \right\rceil.
\end{equation}
The guarantee requires exchangeability, which serial dependence and regime switching violate. Consequently, a fixed calibration quantile may under-cover after volatility increases and over-cover after decreases ~\citep{barber2023conformal}.

\subsection{Adaptive Conformal Inference (ACI)}
\label{sec:aci}
ACI~\citep{gibbscandes2021} adapts the miscoverage level online.
Let $\alpha\in(0,1)$ be the target miscoverage rate and $\alpha_t$ the
working level at time $t$ (initialized at $\alpha_1=\alpha$).
After observing the miscoverage indicator
$\mathrm{err}_t = \mathbb{I}\{y_t \notin \hat{C}_t(\alpha_t)\}$,
ACI updates
\begin{equation}
    \alpha_{t+1} = \alpha_t + \gamma\,
      \bigl(\alpha - \mathrm{err}_t\bigr),
    \label{eq:aci_update}
\end{equation}
where $\gamma>0$ is a step-size (learning rate).
When recent intervals undercover ($\mathrm{err}_t=1$), $\alpha_t$
decreases and intervals widen; when they overcover
($\mathrm{err}_t=0$), $\alpha_t$ increases and intervals shrink.
\citet{gibbscandes2021} show that ACI achieves asymptotically valid
long-run coverage
\begin{equation}
    \left|
    \frac{1}{T}\sum_{t=1}^{T}\mathrm{err}_t-\alpha
    \right|
    \le
    \frac{\max\{\alpha_1,\,1-\alpha_1\}+\gamma}
         {\gamma T}.
    \label{eq:aci_guarantee}
\end{equation}
for any data sequence, but the choice of $\gamma$ critically governs
the trade-off between adaptation speed and interval stability.

\section{Method}
\label{sec:method}
\subsection{The RegimeUQ Framework}
\subsubsection{AgACI: Expert Aggregation over Adaptation Speeds}
\label{sec:agaci}

A limitation of ACI is its sensitivity to the learning
rate~$\gamma$: small values adapt slowly near regime boundaries,
whereas large values may produce volatile intervals in stable regimes.
AgACI~\citep{zaffran2022adaptive} avoids selecting a single rate by
maintaining $M$ ACI experts with
$\gamma_1<\cdots<\gamma_M$. Expert~$m$ applies
Eq.~\eqref{eq:aci_update} with step size~$\gamma_m$ and produces
$\hat{C}_t^{(m)}
=[\underline{C}_t^{(m)},\overline{C}_t^{(m)}]$.

AgACI was developed for dependent and nonstationary time series, but
not explicitly for abrupt latent regime switches, which can make past
calibration information temporarily stale. We combine DS$^3$M's
regime-dependent forecasts with AgACI experts that adapt residual
uncertainty at different rates.

AgACI aggregates lower and upper bounds separately using Bernstein
Online Aggregation under pinball loss
(BOA)~\citep{wintenberger2017optimal,zaffran2022adaptive}:
\begin{equation}
\begin{aligned}
\hat{C}_t^{\mathrm{AgACI}}
=\Biggl[
&\sum_{m=1}^{M}w_{t,m}^{\mathrm{lo}}
  \underline{C}_t^{(m)},
&\sum_{m=1}^{M}w_{t,m}^{\mathrm{up}}
  \overline{C}_t^{(m)}
\Biggr].
\end{aligned}
\label{eq:agaci_interval}
\end{equation}
The two weight sequences are learned independently, so the interval
need not be symmetric around the point forecast. Aggregating fast- and
slow-adapting experts removes the need to hand-select a single
learning rate~$\gamma$.
\subsubsection{Base Forecaster: Deep Switching State-Space Model}
\label{sec:ds3m_base}
We use DS$^3$M~\citep{xu2026deep} as the base predictor for one-step
forecasting.
DS$^3$M is a latent-variable model with both discrete regimes $d_t$
and continuous latent states $z_t$
(Eqs.~\eqref{eq:regime_trans}--\eqref{eq:emission}), trained via
amortized variational inference.
It yields one-step-ahead point forecasts
$\hat{y}_t = \mathbb{E}[y_t \mid y_{1:t-1}]$ and regime posteriors
$p(d_t \mid y_{1:t})$.

Nonconformity scores are computed from absolute residuals
$s_t = |y_t - \hat{y}_t|$.
The conformal layer (ACI, AgACI, or baselines) uses these scores
online to determine interval widths that target the desired coverage
under nonstationarity.
Importantly, the conformal wrapper is model-agnostic: it can be
applied to any base forecaster, and we use DS$^3$M primarily because
it additionally provides interpretable regime structure for
switch-aligned evaluation.

\subsubsection{Switch-Localization Uncertainty Layer}
\label{sec:switch_localization_method}
Predictive intervals quantify uncertainty in future observations but do
not quantify uncertainty in the inferred transition times. Our main
methodological extension addresses this second target. For each
DS$^3$M-detected boundary, we construct a local candidate domain and
return a set of plausible switch locations. We compare established
Bayesian and conformal constructions with bootstrap calibration and
introduce a candidate-wise block-permutation inversion intended to retain
short-range dependence within the candidate segments.
\subsubsection{Baselines and Evaluation Protocol}
\label{sec:baselines}
We structure our evaluation around three tasks, each with task-specific baselines and metrics.
\textbf{Task~1: Forecasting.} We compare DS$^3$M with: \textbf{AR}, an autoregressive model; \textbf{S4}, the Structured State Space Sequence model~\citep{gu2022efficiently}; \textbf{MC-Dropout (MCD)}, a neural network with Monte Carlo dropout for uncertainty estimation; \textbf{GP}, Gaussian Process regression with an RBF kernel; and \textbf{CPD-Forecaster}, a two-stage baseline that first detects change points using ruptures~\citep{truong2020selective} and then fits separate models per segment. These span linear, sequence, approximate
Bayesian, nonparametric, and detect-then-forecast approaches. Task~1 evaluates only their point forecasts, because its purpose is to isolate forecast-center quality. We report RMSE, MAPE, and $R^2$ on the test set to assess point forecast quality, which determines the residual distribution that downstream UQ methods must calibrate.

\textbf{Task~2: Regime Discovery and Switch-Localization Uncertainty.}

\textit{Task~2A: Regime / Change-Point Discovery.}
We compare DS$^3$M's latent regime inference against classical change-point detection using \textbf{ruptures (Binseg)}, i.e., binary segmentation with $\ell_2$ cost~\citep{truong2020selective} and \textbf{ruptures (PELT)}. For offline change-point detection, Binseg and PELT represent complementary
optimization strategies. Binary segmentation is a fast greedy approximation,
whereas PELT solves a penalized segmentation problem exactly under its
pruning conditions. DS$^3$M regime switches are extracted from the posterior $p(d_t \mid y_{1:T})$ by detecting transitions where $d_t \neq d_{t-1}$. We report the number of detected switches and visualize regime alignment to assess whether the learned switching structure captures meaningful distributional changes.

\textit{Task~2B: Switch-Localization Uncertainty.}
Point estimates of regime boundaries do not indicate how precisely a switch has been localized. We therefore introduce a switch-localization uncertainty layer that converts each detected boundary into a candidate set of plausible switch locations. We compare Bayesian, conformal, bootstrap, and dependence-aware constructions, and evaluate their localization coverage and candidate-set size on controlled and semi-synthetic experiments with known switch locations.

\textbf{Task~3: Uncertainty Quantification.}
We compare six UQ methods, all sharing the same DS$^3$M point forecasts: \textbf{Naive}, DS$^3$M predictive quantiles from the generative model (no conformal correction); \textbf{Gaussian}, symmetric intervals $\hat{y}_t \pm z_{1-\alpha/2}\,\hat{\sigma}$ with $\hat{\sigma}$ given by a rolling residual standard deviation; \textbf{Split CP}, a fixed quantile from a held-out calibration set~\citep{lei2018distribution}; \textbf{EnbPI}, sequential conformal with bootstrap ensemble residuals~\citep{xu2021conformal}; \textbf{ACI}, a single learning rate $\gamma$~\citep{gibbscandes2021}; and \textbf{AgACI}~\citep{zaffran2022adaptive}, BOA aggregation of $M$ ACI experts with $\gamma_m$. 
All methods target nominal $1-\alpha = 90\%$ marginal coverage. We report empirical coverage and median interval length.

\section{Experiments}
\label{sec:experiments}

Our empirical evaluation follows a single end-to-end pipeline that naturally decomposes into the above three tasks. We additionally include a controlled synthetic study to validate adaptation behavior under known distribution shifts.

\textbf{Datasets.}
We evaluate on one synthetic benchmark (Toy) and real-world datasets: Sleep, Unemployment, Electricity, and Hangzhou. We follow the data preprocessing used in DS$^3$M \citep{xu2026deep}. In addition, we added a sales dataset from a real company.
\emph{Toy (synthetic).} A piecewise-stationary synthetic series with known latent regimes and switch times, used to provide ground truth for regime boundaries and to stress-test methods under controlled distribution shifts \citep{xu2026deep}.
\emph{Sleep.} A univariate physiological time series (respiration) with nonstationary structure over time ~\citep{ghahramani2000variational,xu2026deep}.
\emph{Unemployment.} A univariate macroeconomic time series (monthly US unemployment rate) with long-term trends and structural changes.\footnote{\scriptsize\url{https://fred.stlouisfed.org/series/UNRATE}}
\emph{Electricity.} A multivariate load dataset reshaped into daily curves ~\citep{xu2021electricity}.
\emph{Hangzhou.} A multivariate metro passenger flow dataset with 80 stations per time step.\footnote{\scriptsize\url{https://tianchi.aliyun.com/competition/entrance/231708/}}
\emph{Sales dataset.} A proprietary weekly sales dataset from a company. In this paper, we use only a timestamp index and a single sales-volume target series (off-trade volume). The series exhibits pronounced seasonal peaks (notably end-of-year holidays and other festival periods), making it a realistic stress test for switch-local calibration. Due to confidentiality, we report aggregate metrics and do not release raw records.

\subsection{Task 1: Forecasting Performance}
\label{sec:task1_forecasting}
Task~1 verifies that the base forecaster provides competitive point predictions, since interval efficiency depends on residual quality.
We benchmark DS$^3$M against five forecasting baselines (AR, S4, MC-Dropout, GP, and a CPD-based forecaster) using RMSE, MAPE, and $R^2$ on the test set (\Cref{tab:task1_allmodels_combined}).

DS$^3$M achieves the lowest RMSE and the highest $R^2$ on all six datasets, and the lowest MAPE on four of the six datasets. The largest RMSE improvements occur on Unemployment and Sales, where its regime-switching inductive bias is particularly beneficial. On Hangzhou, DS$^3$M outperforms S4 in RMSE, $R^2$, and MAPE. Sales remains challenging because of its sparse sales spikes: DS$^3$M obtains the best RMSE and $R^2$, but its MAPE is the highest. These scale-dependent results motivate the use of a model-agnostic conformal wrapper, which calibrates the residual distribution produced by the base
forecaster without requiring the same model to dominate every metric.

\begin{table*}
\centering
\small
\caption{Task~1 (Forecasting) on the test set. We report RMSE, MAPE (\%, lower is better), and $R^2$ (higher is better).}
\label{tab:task1_allmodels_combined}

\setlength{\tabcolsep}{3.5pt}

\resizebox{\textwidth}{!}{%
\begin{tabular}{l
cccccc
cccccc
cccccc
}
\toprule

& \multicolumn{6}{c}{RMSE}
& \multicolumn{6}{c}{MAPE (\%)}
& \multicolumn{6}{c}{$R^2$} \\
\cmidrule(lr){2-7}\cmidrule(lr){8-13}\cmidrule(lr){14-19}

Dataset
& AR & GP & MCD & S4 & CPD & \dstm
& AR & GP & MCD & S4 & CPD & \dstm
& AR & GP & MCD & S4 & CPD & \dstm \\
\midrule

Toy
& 13.20 & 18.70 & 13.68 & 14.12 & 15.69 & \textbf{11.73}
& 217.28 & 175.54 & 167.66 & 161.76 & 224.04 & \textbf{107.29}
& 0.552 & 0.101 & 0.519 & 0.487 & 0.367 & \textbf{0.646} \\

Sleep
& 1223 & 2332 & 1206 & 1220 & 1385 & \textbf{1204}
& 27.68 & 49.62 & 29.42 & 29.29 & 28.13 & \textbf{27.44}
& 0.472 & $-$0.919 & 0.487 & 0.475 & 0.323 & \textbf{0.488} \\

Unemployment
& 0.753 & 0.745 & 0.782 & 0.683 & 0.803 & \textbf{0.394}
& 2.85 & 2.81 & 3.02 & \textbf{2.68} & 3.94 & 3.61
& 0.851 & 0.854 & 0.840 & 0.878 & 0.831 & \textbf{0.959} \\

Electricity
& 1586 & 1610 & 1653 & 1554 & 1669 & \textbf{1283}
& 2.23 & 2.25 & 2.35 & 2.11 & 2.35 & \textbf{2.00}
& 0.955 & 0.954 & 0.952 & 0.957 & 0.951 & \textbf{0.971} \\

Hangzhou
& 19.16 & 13.99 & 13.43 & 11.90 & 23.52 & \textbf{11.82}
& 41.91 & 32.35 & 33.07 & 31.25 & 38.95 & \textbf{25.02}
& 0.904 & 0.949 & 0.953 & 0.963 & 0.856 & \textbf{0.964} \\

Sales
& 15577 & 14530 & 15252 & 14855 & 15208 & \textbf{11822}
& 89.93 & 70.50 & 74.71 & \textbf{63.85} & 65.82 & 120.93
& $-$0.080 & 0.060 & $-$0.035 & 0.018 & $-$0.030 & \textbf{0.378} \\

\bottomrule
\end{tabular}%
}
\end{table*}

\subsection{Task 2A: Regime/Change-Point Discovery}\label{sec:task2_cpd}
We compare the number of regime switches inferred by DS$^3$M to a classical change-point detection baseline (Binseg and PELT from ruptures).
DS$^3$M switches are extracted from the posterior $p(d_t \mid y_{1:T})$ by counting transitions where $d_t \neq d_{t-1}$.

\begin{figure}
\centering
\includegraphics[width=0.95\columnwidth]{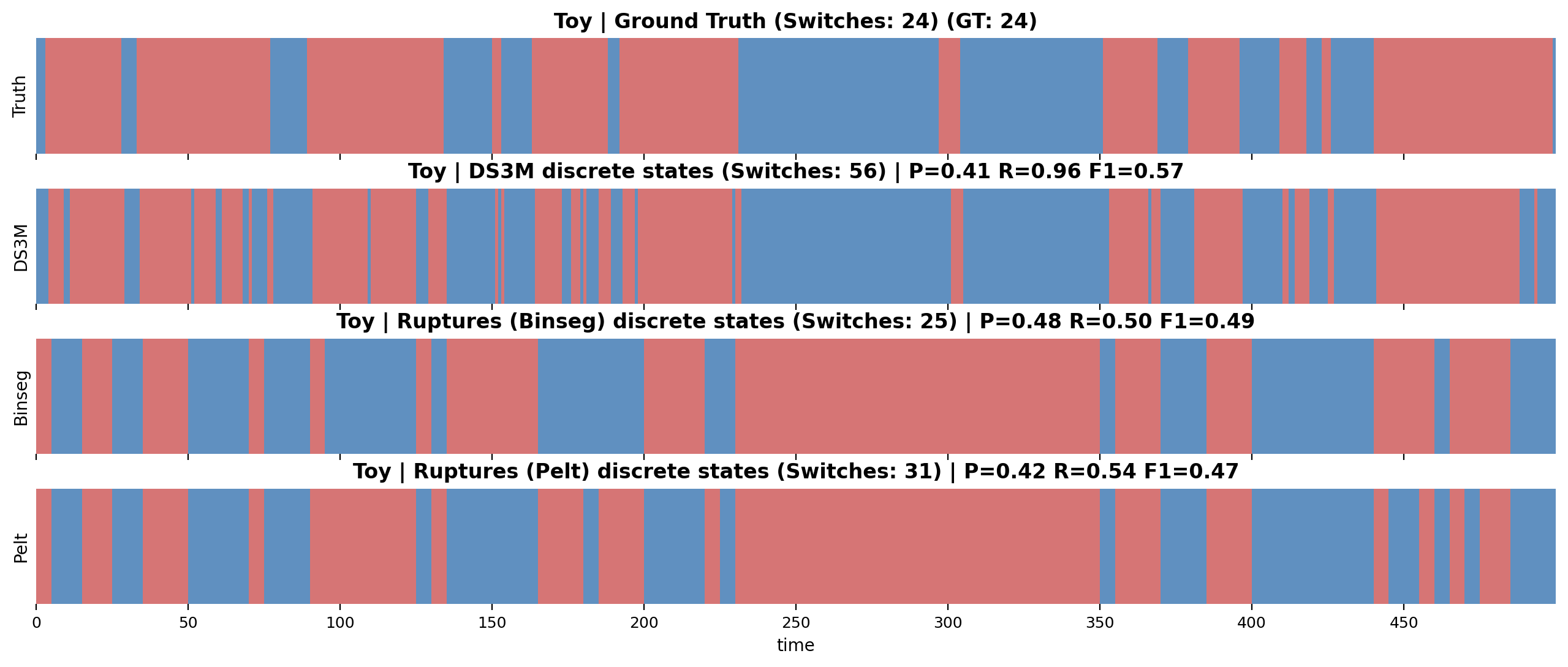}
\caption{Toy (synthetic): regime assignments over time. Top: ground truth. Middle: DS$^3$M. Bottom: ruptures baselines.}
\label{fig:cpd_toy_gt}
\end{figure}

\textbf{Toy with ground truth}\label{sec:task2_toy_gt}
We first evaluate regime/change-point discovery on a synthetic Toy dataset with ground-truth switch locations. This allows comparison of switch detection quality beyond raw switch counts, as shown in~\Cref{fig:cpd_toy_gt}.
We compare DS$^3$M to two classical ruptures baselines (Binseg and PELT) and report precision, recall, F1, computed against the ground-truth switch set as shown in~\cref{tab:task2_discovery}. 

\begin{figure*}
\centering
\begin{subfigure}{0.32\textwidth}
  \centering
  \includegraphics[
    width=\linewidth,
    trim=0 8 0 8,
    clip
  ]{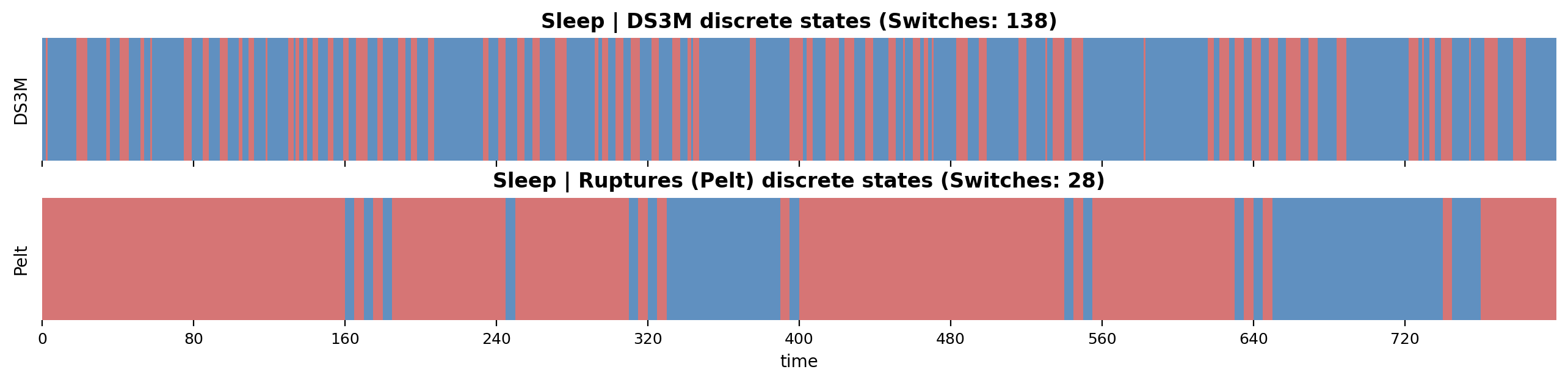}
  \caption{Sleep}
  \label{fig:cpd_sleep}
\end{subfigure}
\hfill
\begin{subfigure}{0.32\textwidth}
  \centering
  \includegraphics[
    width=\linewidth,
    trim=0 8 0 8,
    clip
  ]{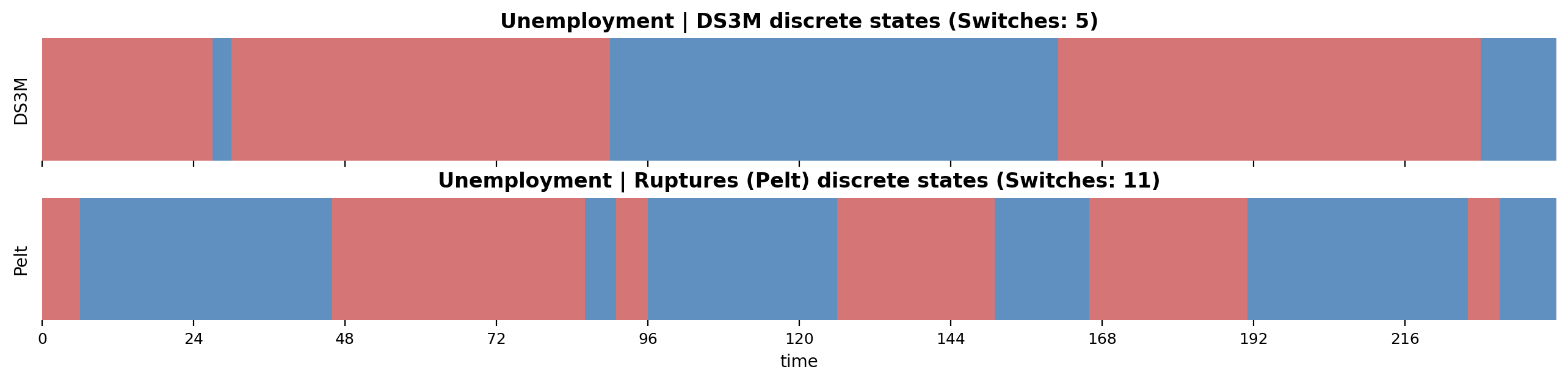}
  \caption{Unemployment}
  \label{fig:cpd_unemp}
\end{subfigure}
\hfill
\begin{subfigure}{0.32\textwidth}
  \centering
  \includegraphics[
    width=\linewidth,
    trim=0 8 0 8,
    clip
  ]{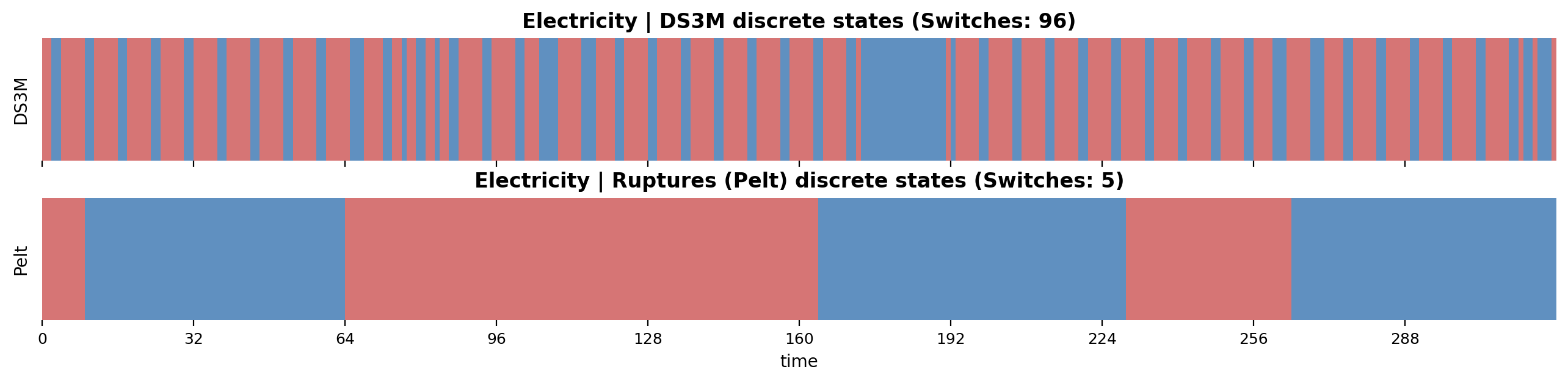}
  \caption{Electricity}
  \label{fig:cpd_elec}
\end{subfigure}

\begin{subfigure}{0.32\textwidth}
  \centering
  \includegraphics[
    width=\linewidth,
    trim=0 8 0 8,
    clip
  ]{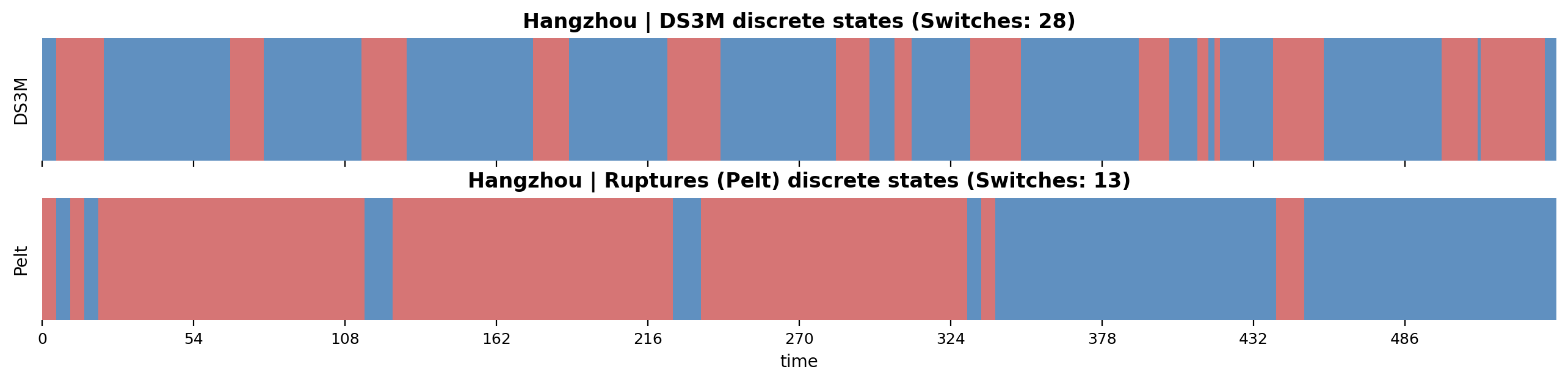}
  \caption{Hangzhou}
  \label{fig:cpd_hangzhou}
\end{subfigure}
\hspace{0.02\textwidth}
\begin{subfigure}{0.32\textwidth}
  \centering
  \includegraphics[
    width=\linewidth,
    trim=0 8 0 8,
    clip
  ]{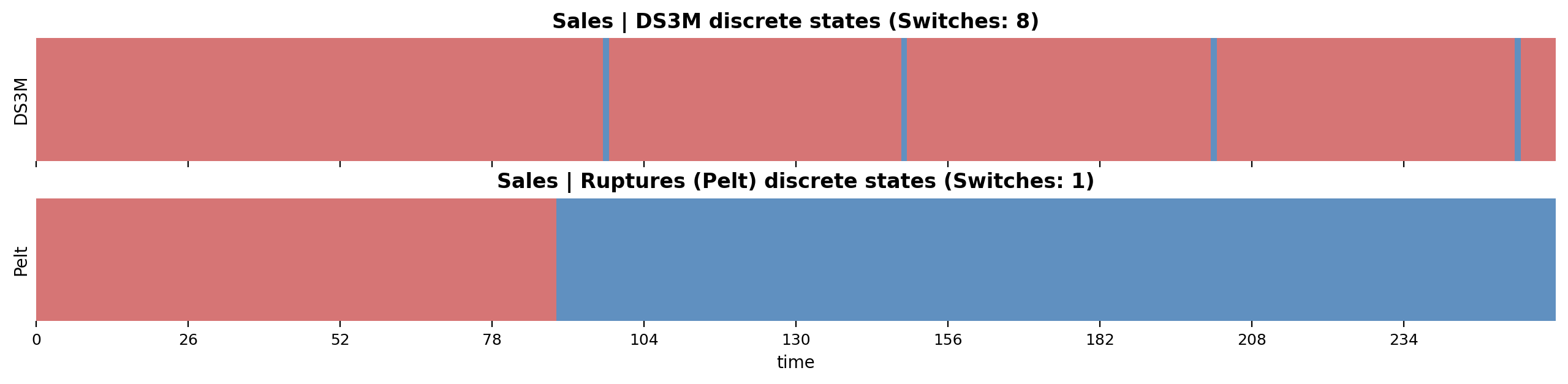}
  \caption{Sales}
  \label{fig:cpd_sale}
\end{subfigure}

\caption{Regime assignments inferred by DS$^3$M and the corresponding
ruptures segmentation on real datasets.}
\label{fig:task2_regime_heatmaps_real}

\end{figure*}

\textbf{Real dataset: Regime heatmaps}
\label{sec:task2_heatmaps}
We visualize regime structure on real datasets by comparing DS$^3$M's inferred latent regimes to an offline CPD baseline (ruptures, PELT).
Each panel shows DS$^3$M regime assignments (top) and the corresponding ruptures segmentation (bottom) over the same time axis, as shown in Figure~\ref{fig:task2_regime_heatmaps_real}.
These heatmaps complement the switch-count summary in Table~\ref{tab:task2_discovery} by illustrating where boundaries align and where DS$^3$M captures finer-grained switching structure.

DS$^3$M achieves high recall on the Toy series but also over-segments,
producing false-positive boundaries. This does not affect the global
coverage and interval-length comparisons in Task~3, because AgACI is
calibrated from forecasts and residuals rather than inferred switches.
It may, however, create additional candidate windows in Task~2B.
We therefore interpret localization results conditionally on a detected
or known switch, rather than as joint detection-and-localization
guarantees.

\begin{table*}
\centering
\footnotesize
\setlength{\tabcolsep}{5.2pt}
\renewcommand{\arraystretch}{0.7}
\fontsize{9pt}{9pt}\selectfont 
\caption{Coverage and median localization-set size at the nominal
$90\%$ level, smaller sets are preferred.}
\label{tab:switch_localization}
\begin{tabular}{llcccccccc}
\toprule
\multirow{2}{*}{Regime}
& \multirow{2}{*}{Signal}
& \multicolumn{2}{c}{Bayes}
& \multicolumn{2}{c}{Raw MCP}
& \multicolumn{2}{c}{Boot}
& \multicolumn{2}{c}{Block perm.}
\\
\cmidrule(lr){3-4}
\cmidrule(lr){5-6}
\cmidrule(lr){7-8}
\cmidrule(lr){9-10}
& & Cov. & Med.\ $\lvert C\rvert$
& Cov. & Med.\ $\lvert C\rvert$
& Cov. & Med.\ $\lvert C\rvert$
& Cov. & Med.\ $\lvert C\rvert$
\\
\midrule
\multirow{3}{*}{Synthetic}
& AR(1) mean shift
& 61\% & 4.0
& 68\% & 31.0
& 81\% & 8.0
& 92\% & 17.0
\\
& Mean shift
& 88\% & 10.0
& 90\% & 61.0
& 92\% & 12.0
& 90\% & 10.0
\\
& Variance shift
& 90\% & 12.0
& 90\% & 159.0
& 90\% & 13.0
& 86\% & 12.0
\\
\midrule
\multirow{6}{*}{Semi-syn.\ real residuals}
& Sales mean
& 66\% & 4.5
& 74\% & 24.0
& 74\% & 24.0
& 87\% & 32.5
\\
& Sales var
& 9\% & 3.0
& 68\% & 105.0
& 67\% & 50.5
& 77\% & 123.0
\\
& Sleep mean
& 85\% & 4.5
& 68\% & 24.0
& 90\% & 9.5
& 95\% & 18.0
\\
& Sleep var
& 31\% & 8.5
& 70\% & 97.5
& 52\% & 21.5
& 56\% & 26.5
\\
& Unemployment mean
& 17\% & 3.0
& 0\% & 0.0
& 13\% & 1.0
& 40\% & 34.0
\\
& Unemployment var
& 15\% & 6.5
& 0\% & 0.0
& 37\% & 29.5
& 49\% & 40.0
\\
\bottomrule
\end{tabular}
\end{table*}
\subsection{Task 2B: UQ for Switch Localization}\label{sec:switch_localization}
Task~2A evaluates switch detection through point estimates,
but a detected boundary alone does not indicate whether the residual
evidence pins down a precise location or remains compatible with a broad
range of candidate times. We therefore complement each \dstm-detected
switch with an
uncertainty set over its
location~\citep{hore2026conformal}, and compare
four constructions based on Bayesian posterior inference, conformal
$p$-values, bootstrap calibration, and permutation-test inversion.
\begin{table}
\centering
\small
\setlength{\tabcolsep}{3.5pt}
\renewcommand{\arraystretch}{0.82}
\caption{Task~2 regime-discovery results.}
\label{tab:task2_discovery}

\begin{tabular*}{\columnwidth}{
    @{\extracolsep{\fill}}
    lccccc
    @{}
}
\toprule
\multicolumn{6}{c}{\textbf{Toy: detection against ground truth}} \\
Method & \#Sw. & Prec. & Recall & F1 & \\
\midrule
DS$^3$M & 56 & 0.41 & \textbf{0.96} & \textbf{0.57} & \\
Binseg  & 25 & \textbf{0.48} & 0.50 & 0.49 & \\
PELT    & 31 & 0.42 & 0.54 & 0.47 & \\

\midrule
\multicolumn{6}{c}{\textbf{Real datasets: number of switches}} \\
Method & Sleep & Unempl. & Electricity & Hangzhou & Sales \\
\midrule
DS$^3$M & 138 & 5  & 96 & 28 & 8 \\
ruptures & 28  & 11 & 5  & 13 & 1 \\
\bottomrule
\end{tabular*}
\end{table}

\begin{figure*}
    \centering
    \includegraphics
    [
        width=0.9\textwidth,
        trim=0 8 0 5,
        clip
    ]{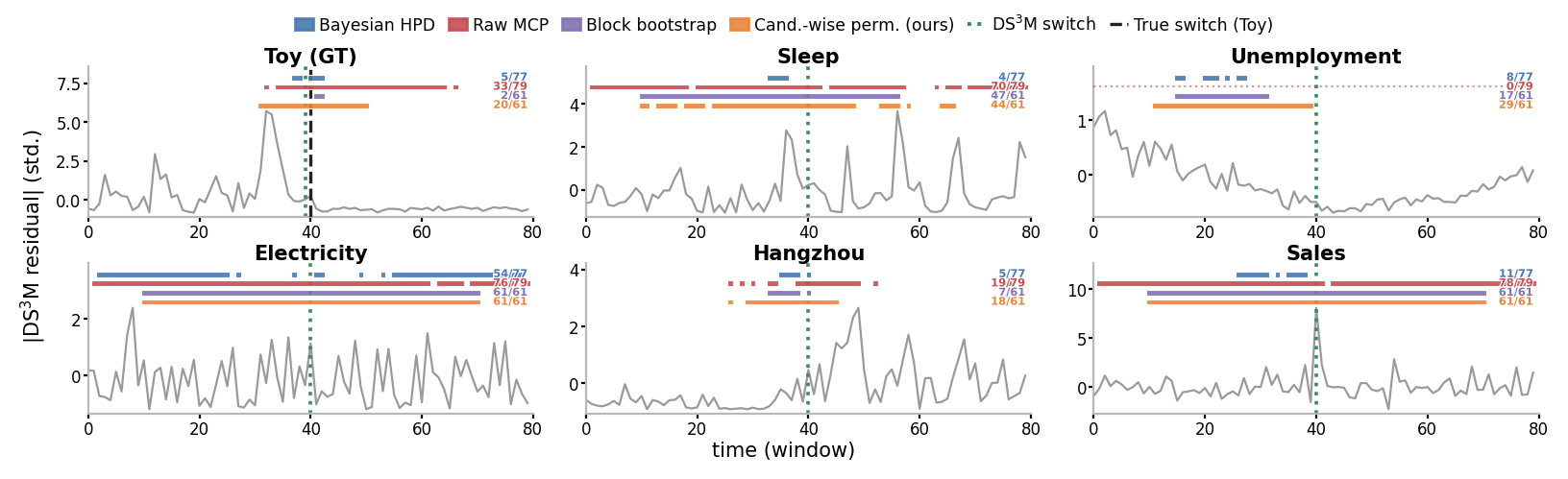}

\caption{Switch-localization diagnostics. Colored segments denote retained
candidates; green dotted lines mark DS$^3$M switches and the black dashed
line the Toy ground truth. Broad sets indicate weak localization; real-data
panels are qualitative.}
\label{fig:localization_gallery}
\end{figure*}

\textbf{Localization signal and statistic.}
Let $r_t=y_t-\widehat{y}_t$ be the one-step-ahead \dstm forecast residual
(first coordinate for multivariate series), standardized once over the
full series, $s_t=(r_t-\overline{r})/(\widehat{\sigma}_r+\varepsilon)$.
Coverage experiments operate on local windows of this signed signal;
the qualitative gallery in Figure~\ref{fig:localization_gallery} uses the
standardized residual magnitude $|r_t|$. A change in either signal marks
a change in model behaviour, not necessarily a ground-truth regime
change. For a candidate boundary $\tau$ in the admissible domain
$\mathcal{T}$ (at least ten observations per side), let $\ell(\tau)$ be
the two-segment Gaussian profile log-likelihood with per-segment mean and
variance, define $\widehat{\tau}:=\arg\max_{\tau\in\mathcal{T}}\ell(\tau)$ and
$D(\tau):=2[\ell(\widehat{\tau})-\ell(\tau)]$; large $D(\tau)$ disfavors
candidate $\tau$.

\textbf{Uncertainty-set constructions.}
We compare four constructions at target level $1-\alpha$:
\textbf{Bayesian HPD}: the smallest set with posterior mass
$1-\alpha$ under a conjugate Normal--Inverse--Gamma single-change
posterior $p(\tau\mid s_{1:n})$; efficient if the
independent-Gaussian segment model is correct, but its credible
level does not by itself imply frequentist coverage under dependence
or misspecification \citep[cf.][]{berlind2025bayesian,kleijn2012bernstein}.
\textbf{Raw MCP}: the matrix-of-conformal-$p$-values
construction of \citet{dandapanthula2026mcp}, which tests each
candidate with Kolmogorov--Smirnov uniformity tests on per-segment
conformal $p$-values; it assumes exchangeable segments, so its
nominal level is only approximate under serial dependence, and the
set can be empty.
\textbf{Block bootstrap}: an argmax-anchored approximation
calibrating a single, mildly conservative cutoff for $D(\tau)$ by a
circular block bootstrap under the model fitted at $\widehat{\tau}$;
cheaper, but it does not test each candidate separately. \textbf{Candidate-wise block permutation}:
for every $\tau\in\mathcal{T}$, contiguous
non-overlapping blocks of length $L$ are
permuted within the candidate's left and
right segments. We set
\[
L=\operatorname{clip}\left(
\operatorname{round}\left(\frac{2(1+\rho)}{1-\rho}\right),
4,L_{\max}\right),
\]
where $L_{\max}=\max(4,\lfloor n/8\rfloor)$
and $\rho=\min(|\widehat{\rho}_1|,0.95)$,
with $\widehat{\rho}_1$ denoting the sample
lag-one autocorrelation of the full window.
The last block may be shorter, and segments
of length at most $L$ are permuted elementwise.
With $B=199$ permutations, define
\[
p_{\tau}=
\frac{1+\sum_{b=1}^{B}
\mathbb{I}\{D^{(b)}(\tau)\geq
D^{\mathrm{obs}}(\tau)\}}{B+1},
\]
and retain
$C_{1-\alpha}:=\{\tau\in\mathcal{T}:p_{\tau}>\alpha\}$.
Since $D(\widehat{\tau})=0$, the set always
contains $\widehat{\tau}$. For a fixed window and prespecified $L$,
permutation inference is finite-sample valid
under exchangeability of equal-length blocks
within each segment. In practice, our procedure
is approximate due to data-dependent block
length selection, potentially unequal block
lengths, and elementwise permutation of short
segments. The nominal level does not account
for data-dependent switch detection, window
selection, or multiple nearby changes
\citep{jewell2022testing}.
We therefore assess coverage on data with
known injected switches and interpret the sets
on real data as qualitative diagnostics.

\textbf{Evaluation with known switch locations.}
We consider three synthetic settings ($n=200$, switch at $t=90$; 200
replications): an AR(1) mean shift ($\phi=0.5$), an independent mean
shift, and an independent variance shift. We also inject either a
$1.5$-standard-deviation mean shift or a variance doubling near the
center of length-$150$ windows from the signed standardized \dstm
residuals of Sales, Sleep, and Unemployment (100 replications; Monte
Carlo standard errors ${\approx}2$--$5$ points). Coverage is the
fraction of sets containing the injected switch, and $\lvert C\rvert$
is measured over each method's admissible domain. As shown in Table~\ref{tab:switch_localization}, all methods are near nominal under independent shifts, although Raw MCP
requires wide sets (median $\lvert C\rvert=61$--$159$). Under AR(1) dependence, Bayesian HPD covers $61\%$, versus
$92\%$ for block permutation, which returns larger sets. An i.i.d.\
diagnostic yielded
$\Pr(p_\tau\leq0.1)=0.105$ over 200 runs, consistent with nominal
calibration but not exactness under dependence. Semi-synthetic settings
are harder: block permutation generally improves coverage, sometimes
through weak localization (Sales variance: $77\%$ coverage,
median $\lvert C\rvert=123$), while all methods remain below nominal for
Sleep variance and Unemployment. Thus, short windows with dependence,
heteroscedasticity, weak signals, or nearby changes may not reliably
localize switches. Figure~\ref{fig:localization_gallery} shows compact
sets when residual evidence is concentrated and fragmented or near-full
sets when localization is weak; without verified labels, real-data
panels remain qualitative.

\subsection{Task 3: UQ under Regime Switches}
\label{sec:task3_uq}
All methods share the same DS$^3$M point forecasts and target nominal $1{-}\alpha=90\%$ marginal coverage.
Table~\ref{tab:uq_detailed} reports empirical coverage and median interval length.
\textbf{Coverage.}
ACI and AgACI achieve coverage close to the $90\%$ target on
most datasets. Excluding Unemployment, ACI ranges from
$87.1\%$ to $89.7\%$, while AgACI ranges from $84.9\%$ to
$89.0\%$. Unemployment is the main exception, with coverage
of $82.4\%$ for ACI and $76.7\%$ for AgACI. Split CP and
EnbPI sometimes attain higher coverage, but accordingly with
wider intervals. For example, on Electricity, Split CP, EnbPI,
and AgACI achieve coverage of $95.5\%$, $91.4\%$, and
$89.0\%$, with median interval lengths of $5038$, $4105$,
and $3771$, respectively. Gaussian intervals substantially
under-cover on Unemployment ($36.2\%$) and Sales
($10.4\%$), whereas Naive DS$^3$M quantiles over-cover on
these datasets ($99.0\%$ and $100\%$) and produce much wider
intervals.
\textbf{Interval length.}
Using the eligibility criterion stated in Table~4---coverage
between $80\%$ and $95\%$---AgACI provides the narrowest
eligible interval on five of the six datasets. ACI is the only
eligible adaptive method on Unemployment and therefore gives
the selected interval there. These results indicate that BOA
aggregation generally improves interval efficiency while
avoiding dataset-specific selection of a single ACI learning
rate.
\textbf{Coverage--width trade-off.}
The key practical question is not coverage or width alone, but their joint trade-off.
AgACI and ACI cluster near the ideal operating point (close to 90\% coverage, minimal width) across datasets, whereas Split CP and EnbPI either sacrifice coverage for narrow intervals or over-cover with wide ones.

\begin{table*}
\centering
\caption{Task~3 (UQ): Coverage (\%) and median interval length.
Target: 90\%.
\textbf{Bold}: narrowest interval among methods with coverage in
$[80\%,\,95\%]$; ties broken by coverage closest to 90\%.}
\label{tab:uq_detailed}
\footnotesize
\begin{tabular}{l|rr|rr|rr|rr|rr|rr}
\toprule
& \multicolumn{2}{c|}{Naive}
& \multicolumn{2}{c|}{Gaussian}
& \multicolumn{2}{c|}{Split CP}
& \multicolumn{2}{c|}{ACI}
& \multicolumn{2}{c|}{EnbPI}
& \multicolumn{2}{c}{AgACI} \\
Dataset
& Cov & Len
& Cov & Len
& Cov & Len
& Cov & Len
& Cov & Len
& Cov & Len \\
\midrule
Toy
& 92.8 & 33.1
& 69.1 & 24.5
& 89.6 & 39.1
& 87.4 & 28.0
& 87.7 & 39.1
& \textbf{84.9} & \textbf{27.3} \\

Sleep
& 90.5 & 4793
& 69.7 & 2138
& 78.4 & 2418
& 89.7 & 3560
& 89.6 & 3627
& \textbf{88.1} & \textbf{3450} \\

Unemployment
& 99.0 & 1.4
& 36.2 & 0.3
& 58.1 & 0.4
& \textbf{82.4} & \textbf{0.5}
& 76.2 & 0.6
& 76.7 & 0.5 \\

Electricity
& 86.9 & 4004
& 58.3 & 2050
& 95.5 & 5038
& 89.3 & 3941
& 91.4 & 4105
& \textbf{89.0} & \textbf{3771} \\

Hangzhou
& 89.0 & 24.6
& 76.3 & 16.6
& 99.6 & 111.4
& 88.4 & 27.1
& 89.2 & 27.4
& \textbf{85.7} & \textbf{23.4} \\

Sales
& 100 & 88498
& 10.4 & 8266
& 74.8 & 23451
& 87.0 & 27559
& 90.0 & 28056
& \textbf{87.8} & \textbf{26041} \\
\bottomrule
\end{tabular}
\end{table*}
\paragraph{Controlled Synthetic Studies}
\label{sec:task4_controlled}
Because real-data switches and shift magnitudes are unknown, we use synthetic series with known switches to evaluate adaptation under controlled distribution shifts.
\textbf{Experiment 1: Heaviside mean shift.}
We consider a single mean shift at $t=166$ with constant
variance. DS$^3$M identifies the ground-truth boundary but
also produces an additional switch. Gaussian intervals
severely under-cover, whereas Naive and Split CP intervals
are overly conservative. Among the adaptive methods, EnbPI
is closest to the nominal coverage target, while AgACI
produces the narrowest intervals.
\textbf{Experiment 2: AR(1) mean shift under varying variance.}
We generate AR(1) series with a mean shift ($\mu_1{=}{-}20 \to \mu_2{=}2$) at $t{=}250$ and varying variance levels. When variance decreases ($V_1{=}1.0, V_2{=}0.5$), AgACI and ACI adapt more rapidly, producing widths of 9.7--9.8 compared with 10.4--10.5 for CP and EnbPI. Under constant high variance ($V_1{=}V_2{=}3.0$), AgACI remains the most efficient, with width 14.1 at 87.2\% coverage. Overall, AgACI provides the narrowest well-calibrated intervals, with ACI close behind, confirming the benefit of adapting $\alpha_t$ under changing residual distributions.

\section{Discussion and Conclusion}
\label{sec:discussion}

The \textbf{RegimeUQ} framework combines forecasting, latent-regime
discovery, and model-agnostic predictive uncertainty within a single
workflow. Across datasets, the primary advantage of AgACI over
single-rate ACI is robustness to the adaptation parameter: aggregating
experts stabilizes the coverage-width trade-off without requiring
dataset-specific selection of~$\gamma$. However, aggregation does not
always produce qualitatively different switch-local behavior from a
well-chosen ACI expert. Our switch-localization study further shows that a point estimate of a
regime boundary can conceal substantial uncertainty about its precise
location. Narrow parametric sets can be informative when their modeling
assumptions are appropriate, but may substantially undercover under
serial dependence or heteroscedasticity. Candidate-wise block
permutation is generally more robust to dependence, although improved
coverage may require broad sets with limited localization information.
In weak or heterogeneous semi-synthetic settings, none of the evaluated
methods consistently reaches nominal coverage. Accordingly, the
real-data localization sets should be interpreted as diagnostics of
residual evidence rather than formally validated confidence sets,
especially because switch detection and window selection are
data-dependent. The approach also inherits the limitations of its base forecaster:
poor point predictions produce large residuals and therefore wide
conformal intervals. Future work will develop localization procedures
that account for data-dependent switch selection, study simultaneous
inference for multiple nearby switches, and examine BOA expert weights
to understand how adaptation speeds vary across regimes. Locally scaled
nonconformity scores and broader demand-forecasting benchmarks may
further improve efficiency under heteroscedastic and spike-dominated
signals.

In conclusion, the proposed framework brings predictive and structural
uncertainty into a common regime-switching analysis. DS$^3$M supplies
competitive forecasts and candidate regime boundaries, AgACI provides
adaptive residual calibration without selecting a single learning
rate, and the localization layer reveals when inferred boundaries are
weakly identified. The results support the value of studying these
uncertainty objects jointly, while also showing that over-segmentation,
forecaster dependence, and data-dependent boundary selection remain
important limitations. Future work may further study the interaction between regime detection,
localization uncertainty, and predictive calibration.

\bibliography{references}

\newpage
\appendix
\crefalias{section}{appendix}
\onecolumn

\section{Additional Experimental Details}

\subsection{Task 1: Forecasting Performance}
\label{app:task1}

Figure \ref{fig:overlay_task1_2x3} overlays the forecasting methods on the five datasets
shown in the appendix: Toy, Sleep, Unemployment, Electricity,
and Hangzhou. Figures~\ref{fig:overlay_sleep}--\ref{fig:overlay_toy} provide the corresponding per-dataset comparisons for these five datasets, with all six forecasting methods (AR, S4, MCD, GP, CPD, and DS$^3$M). Each panel reports RMSE, $R^2$, and MAPE, complementing the summary in Table~\ref{tab:task1_allmodels_combined}.

\subsection{Task 3: Uncertainty Quantification --- Coverage vs.\ Width Trade-off}
\label{app:task3}
\begin{figure*}[p]
\centering

\begin{subfigure}[b]{0.48\textwidth}
  \centering
  \includegraphics[width=\linewidth]{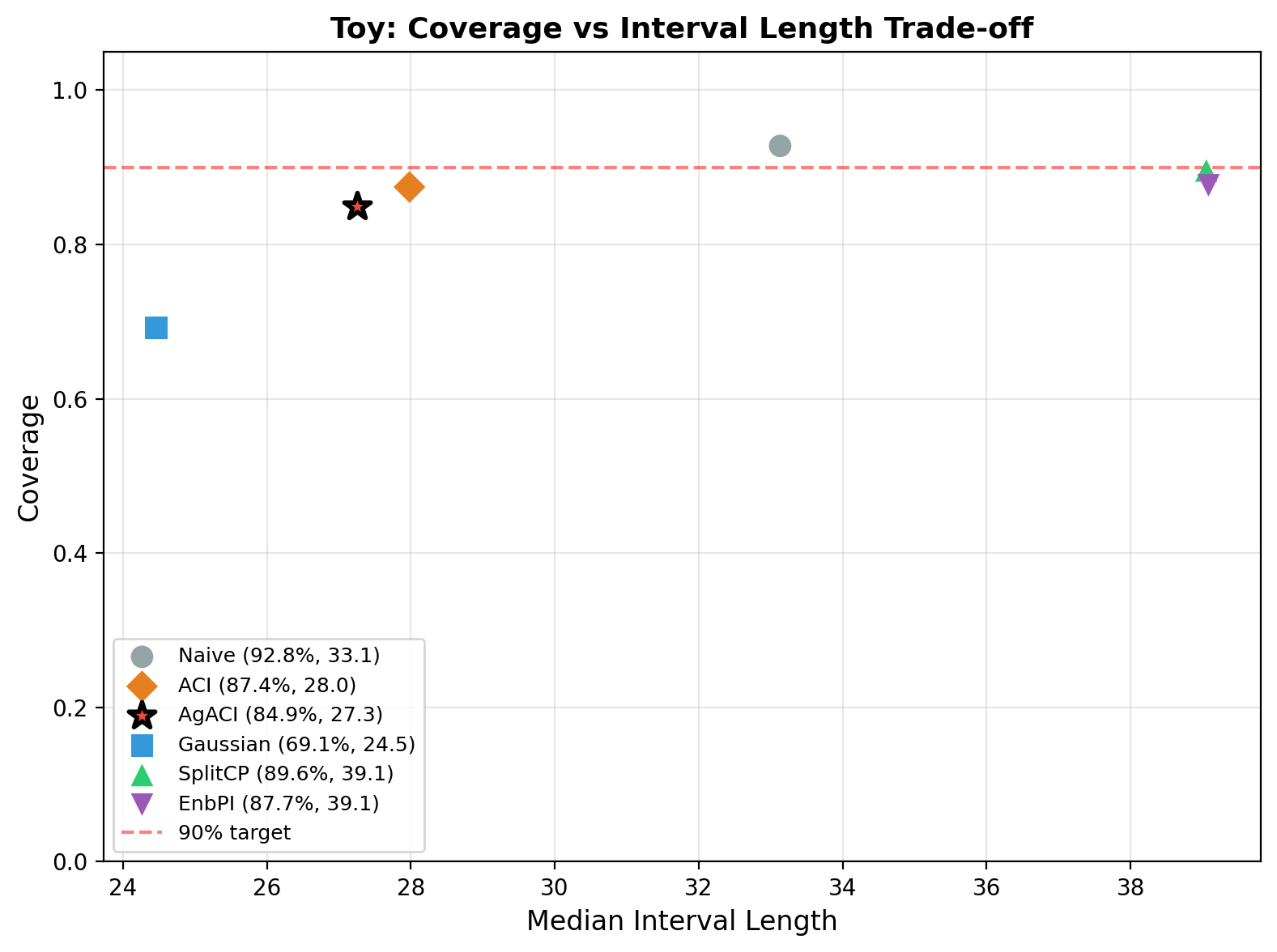}
  \caption{Toy}
  \label{fig:tradeoff_toy}
\end{subfigure}
\hfill
\begin{subfigure}[b]{0.48\textwidth}
  \centering
  \includegraphics[width=\linewidth]{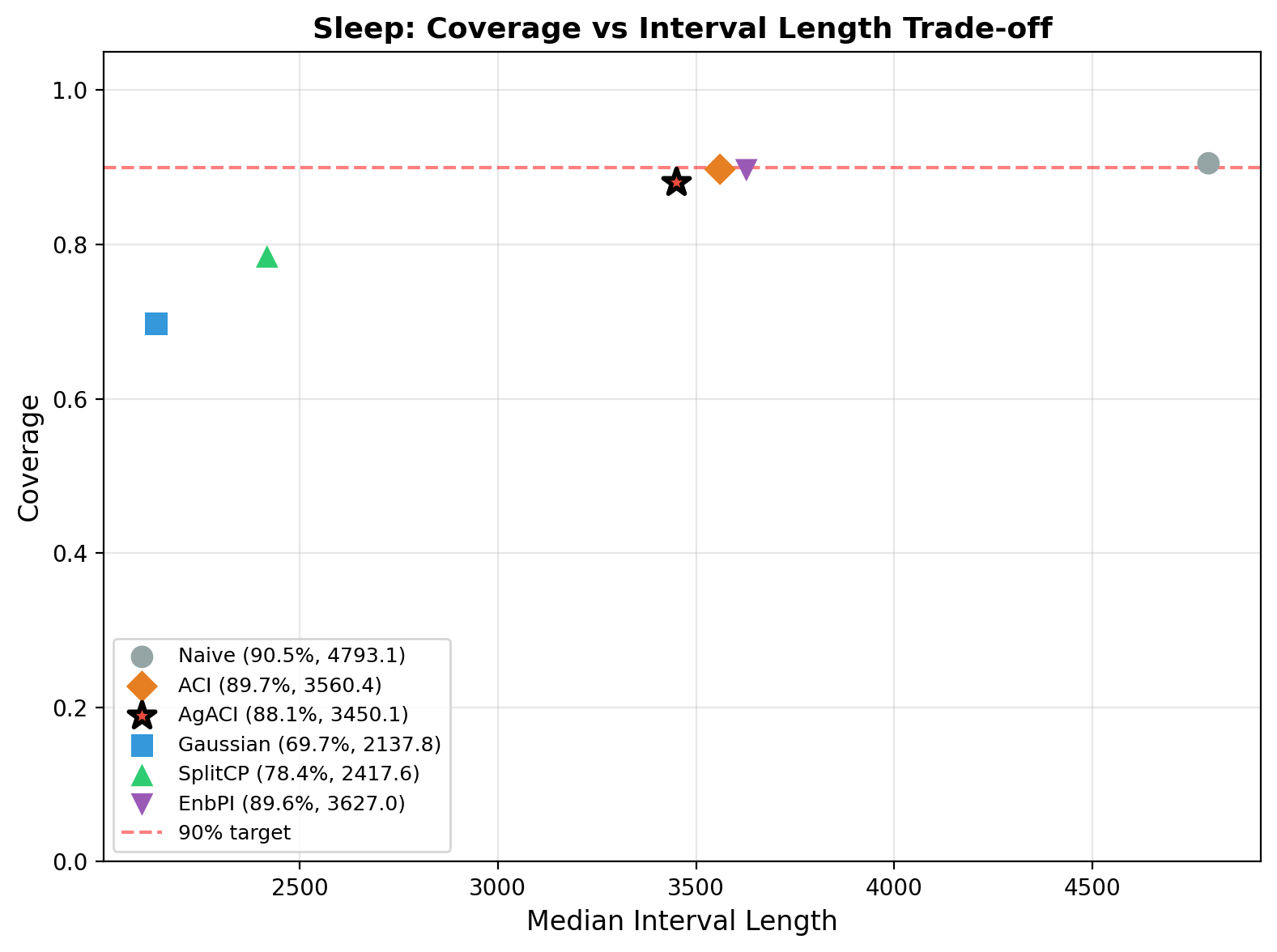}
  \caption{Sleep}
  \label{fig:tradeoff_sleep}
\end{subfigure}

\begin{subfigure}[b]{0.48\textwidth}
  \centering
  \includegraphics[width=\linewidth]{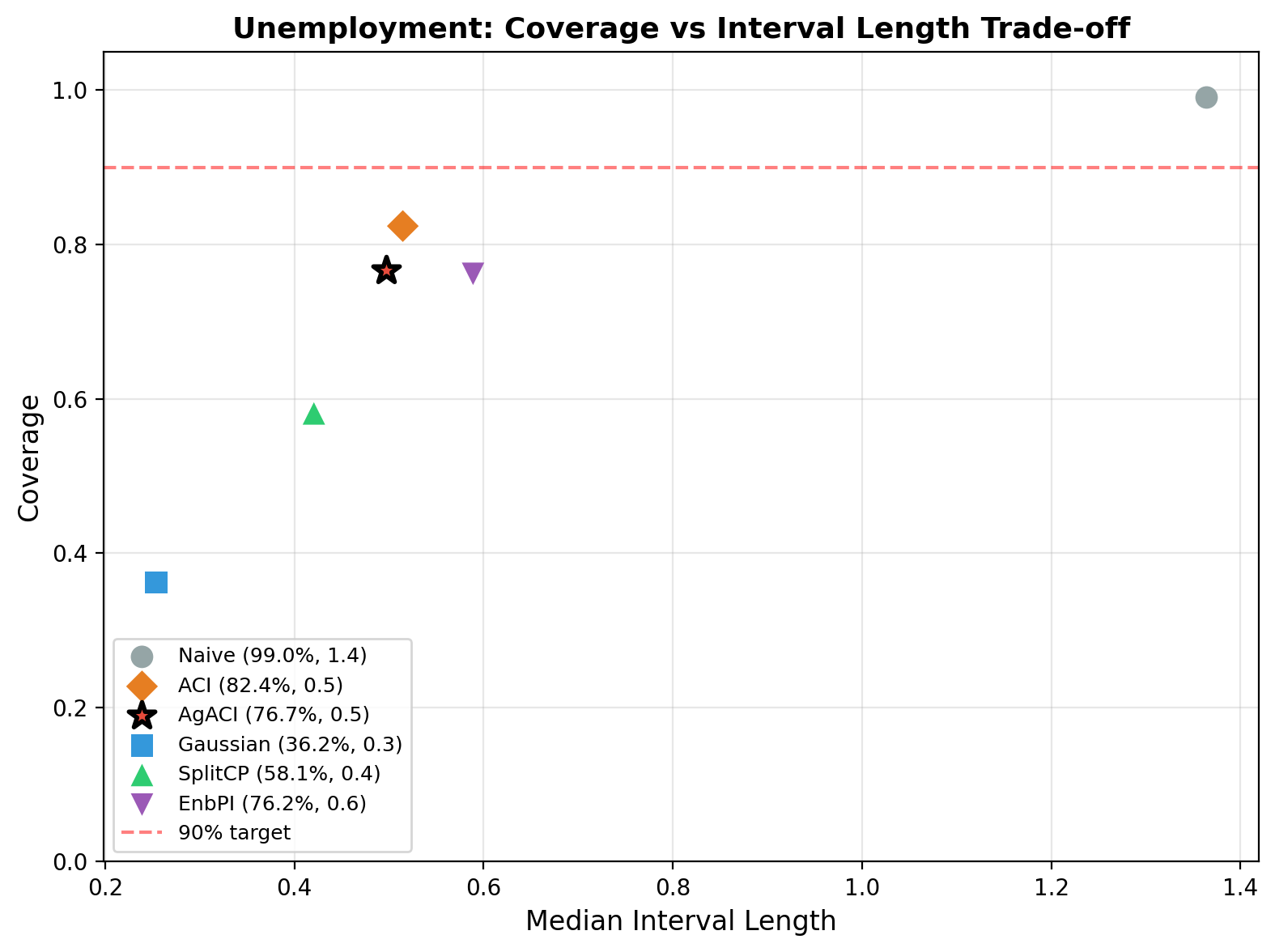}
  \caption{Unemployment}
  \label{fig:tradeoff_unemp}
\end{subfigure}
\hfill
\begin{subfigure}[b]{0.48\textwidth}
  \centering
  \includegraphics[width=\linewidth]{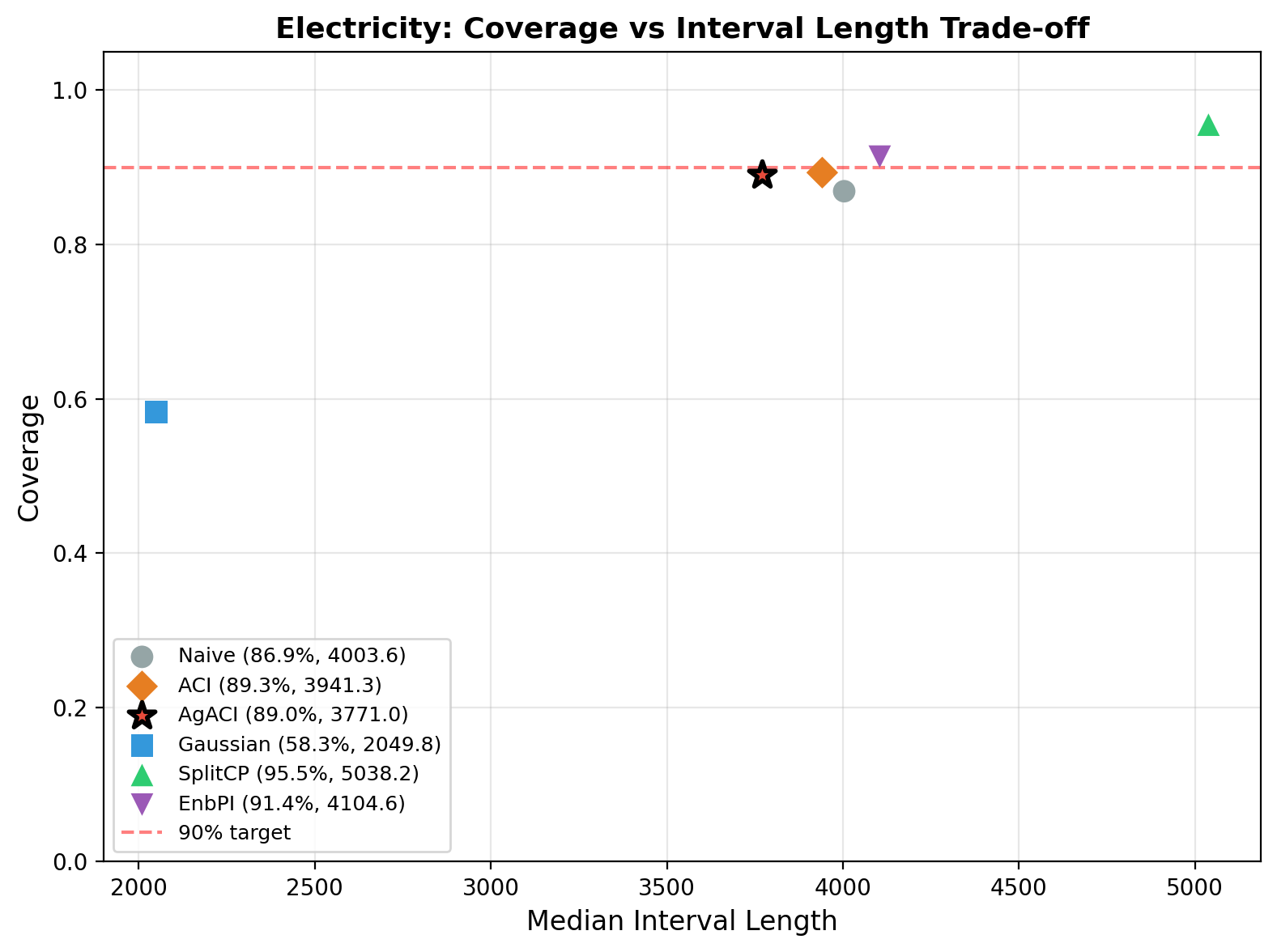}
  \caption{Electricity}
  \label{fig:tradeoff_elec}
\end{subfigure}

\begin{subfigure}[b]{0.48\textwidth}
  \centering
  \includegraphics[width=\linewidth]{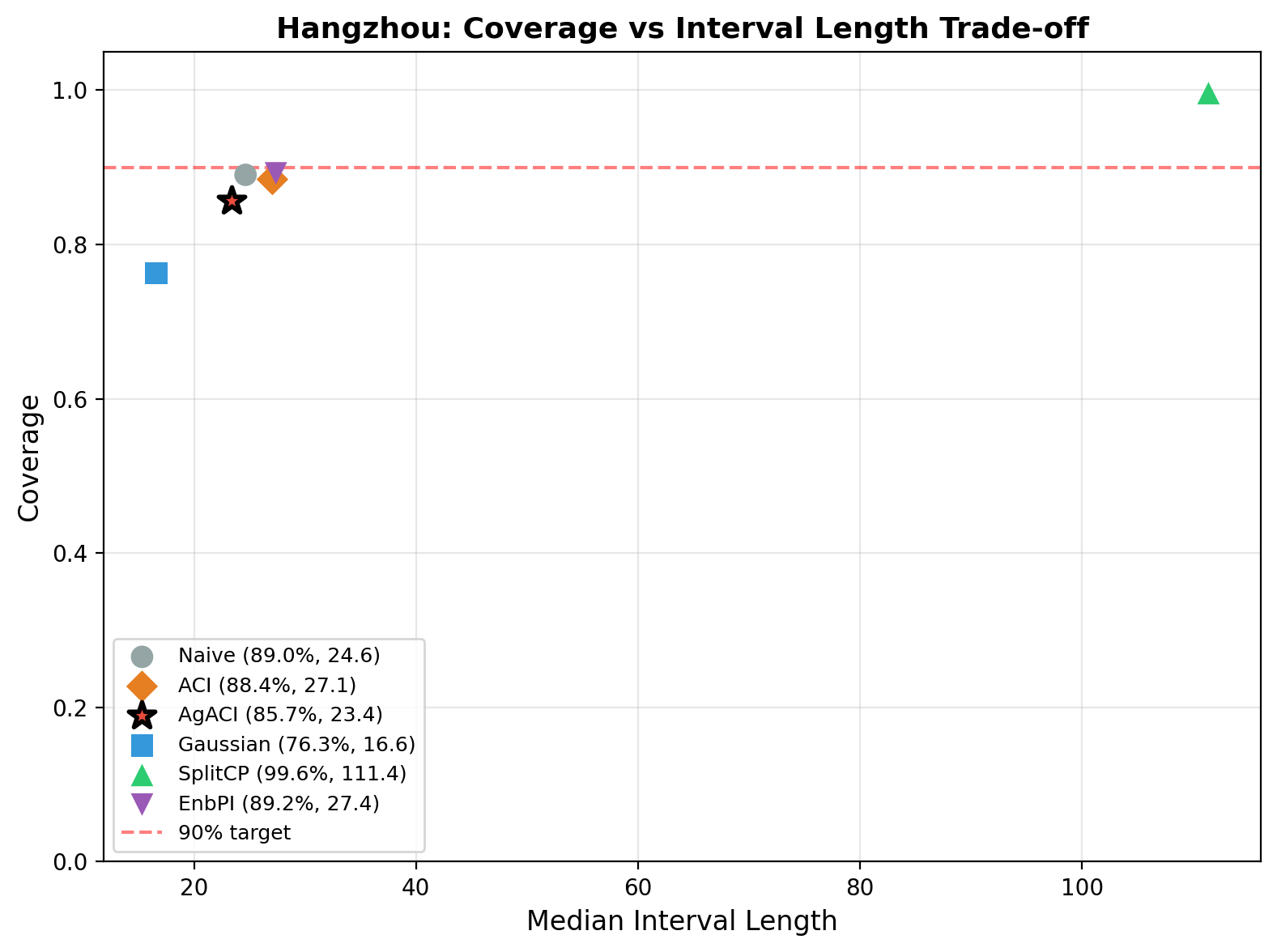}
  \caption{Hangzhou}
  \label{fig:tradeoff_hangzhou}
\end{subfigure}
\hfill
\begin{subfigure}[b]{0.48\textwidth}
  \centering
  \includegraphics[width=\linewidth]{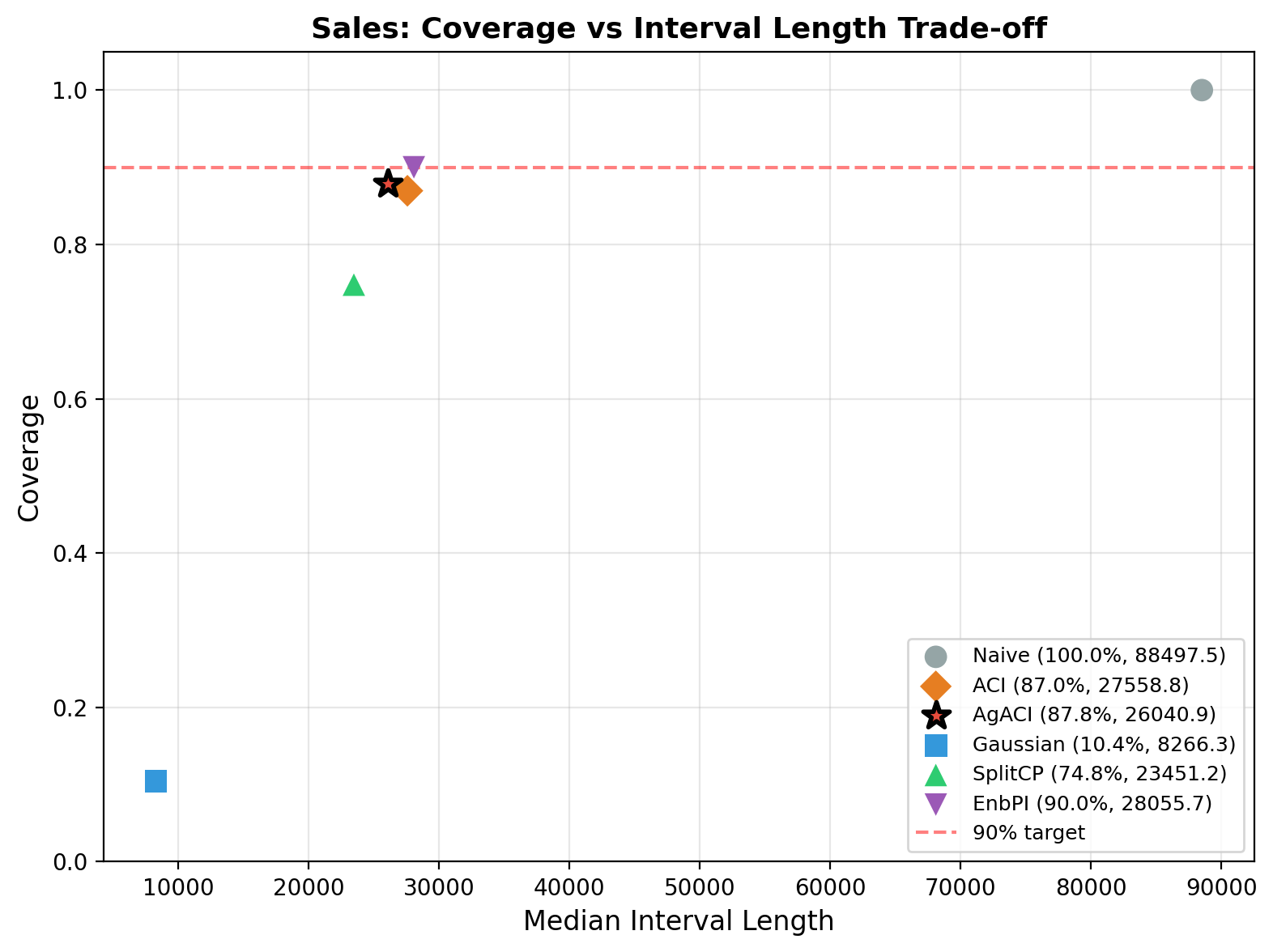}
  \caption{Sales}
  \label{fig:tradeoff_sales}
\end{subfigure}

\caption{Task~3: Coverage vs.\ interval length trade-off. Dashed line: 90\% target. ACI and AgACI cluster nearest to the ideal upper-left region across datasets.}
\label{fig:tradeoff_all}
\end{figure*}

Figures~\ref{fig:tradeoff_toy}--\ref{fig:tradeoff_sales} visualize the coverage--width trade-off using the same results as Table~4. ACI and AgACI lie near the target coverage level on most datasets while generally producing
shorter intervals than Split CP and EnbPI. Unemployment is the main exception, for which all methods except Naive substantially under-cover. Gaussian intervals are narrow but
under-cover severely on several datasets, while Naive
DS$^3$M intervals can be excessively wide, particularly on Sales.

\subsection{Controlled Synthetic Studies}
\label{app:task4}

This section provides full UQ interval comparisons for the
controlled synthetic experiments described in the main text.
Each figure shows all six methods on the same series, with per-method coverage and median interval length annotated in the panel titles.
The red dashed line marks the ground-truth switch at
$t=166$ in Figure~\ref{fig:exp1_uq_all}  and at $t=250$ in Figures~\ref{fig:exp2_high_to_low} and~\ref{fig:exp2_constant}.

\subsubsection{Experiment 1: Heaviside Mean Shift}

\begin{figure}[p]
\centering
\includegraphics[width=0.88\columnwidth]{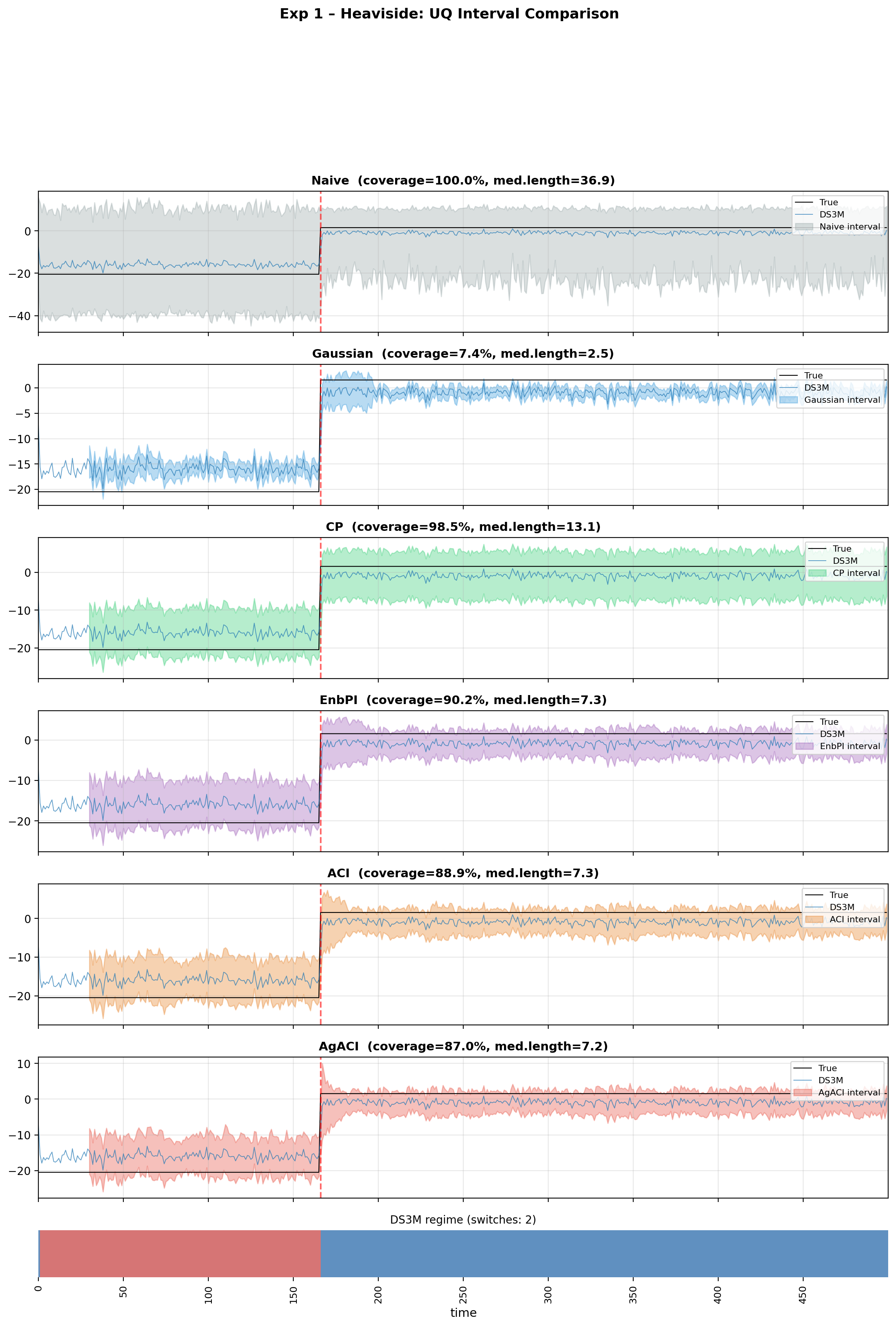}
\caption{Exp.~1 (Heaviside): UQ comparison. AgACI achieves the best trade-off.}
\label{fig:exp1_uq_all}
\end{figure}

Figure~\ref{fig:exp1_uq_all} presents the full UQ
comparison for the Heaviside signal, whose ground-truth
boundary occurs at $t=166$. Naive intervals attain $100\%$
coverage but have median length $36.9$. Gaussian intervals
are too narrow and attain only $7.4\%$ coverage. Split CP
over-covers at $98.5\%$ with median length $13.1$. EnbPI
attains $90.2\%$ coverage with median length $7.3$, while
ACI attains $88.9\%$ coverage with the same length. AgACI
gives the shortest adaptive interval, with median length
$7.2$, although its coverage is lower at $87.0\%$. The
DS$^3$M regime sequence contains two inferred switches, one
of which aligns with the known boundary.

\subsubsection{Experiment 2: AR(1) Mean Shift under Varying Variance.}

\begin{figure}[p]
\centering
\includegraphics[width=0.88\columnwidth]{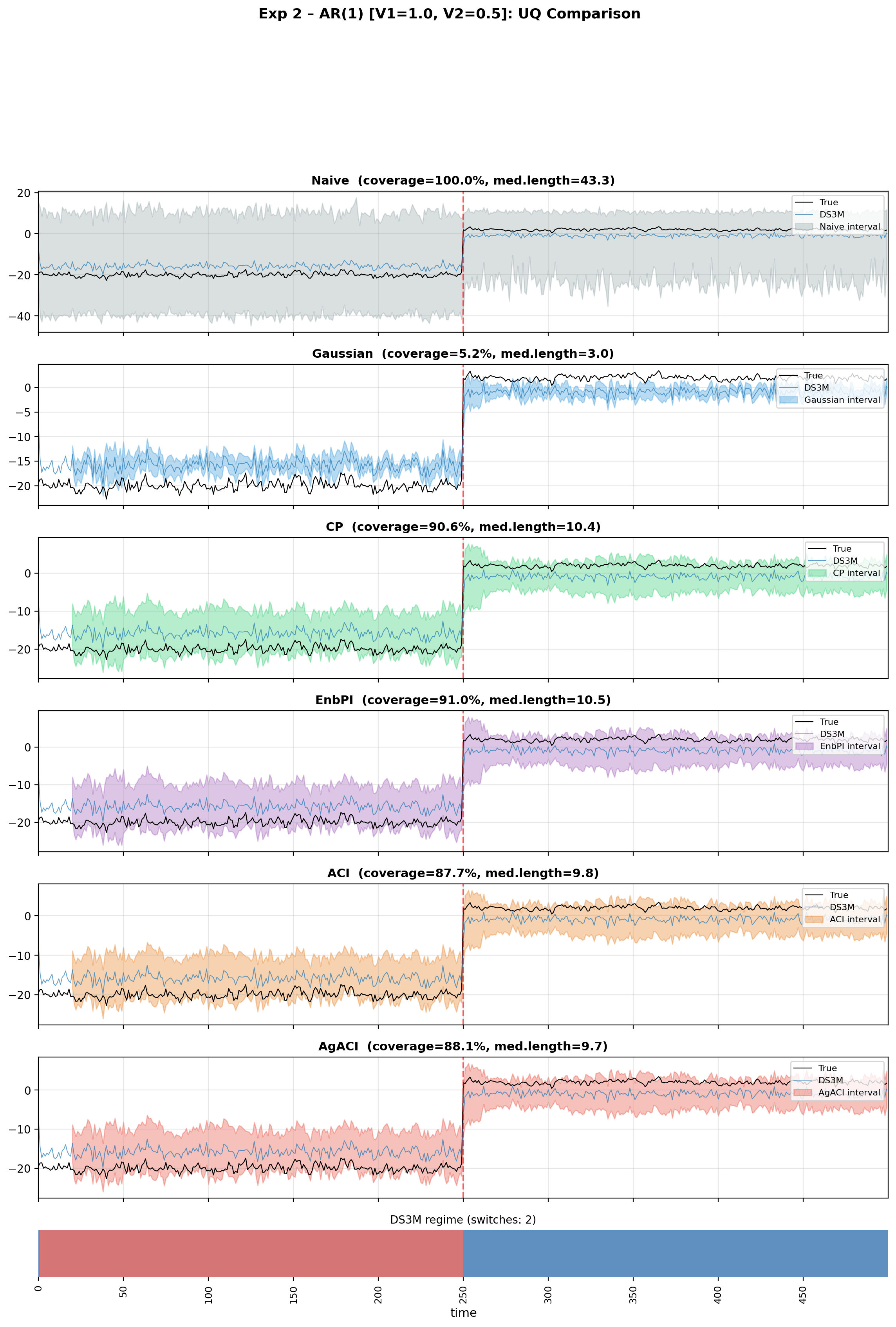}
\caption{Exp.~2 ($V_1{=}1.0$, $V_2{=}0.5$): Adaptive methods contract intervals after the variance drop.}
\label{fig:exp2_high_to_low}
\end{figure}

\begin{figure}[p]
\centering
\includegraphics[width=0.88\columnwidth]{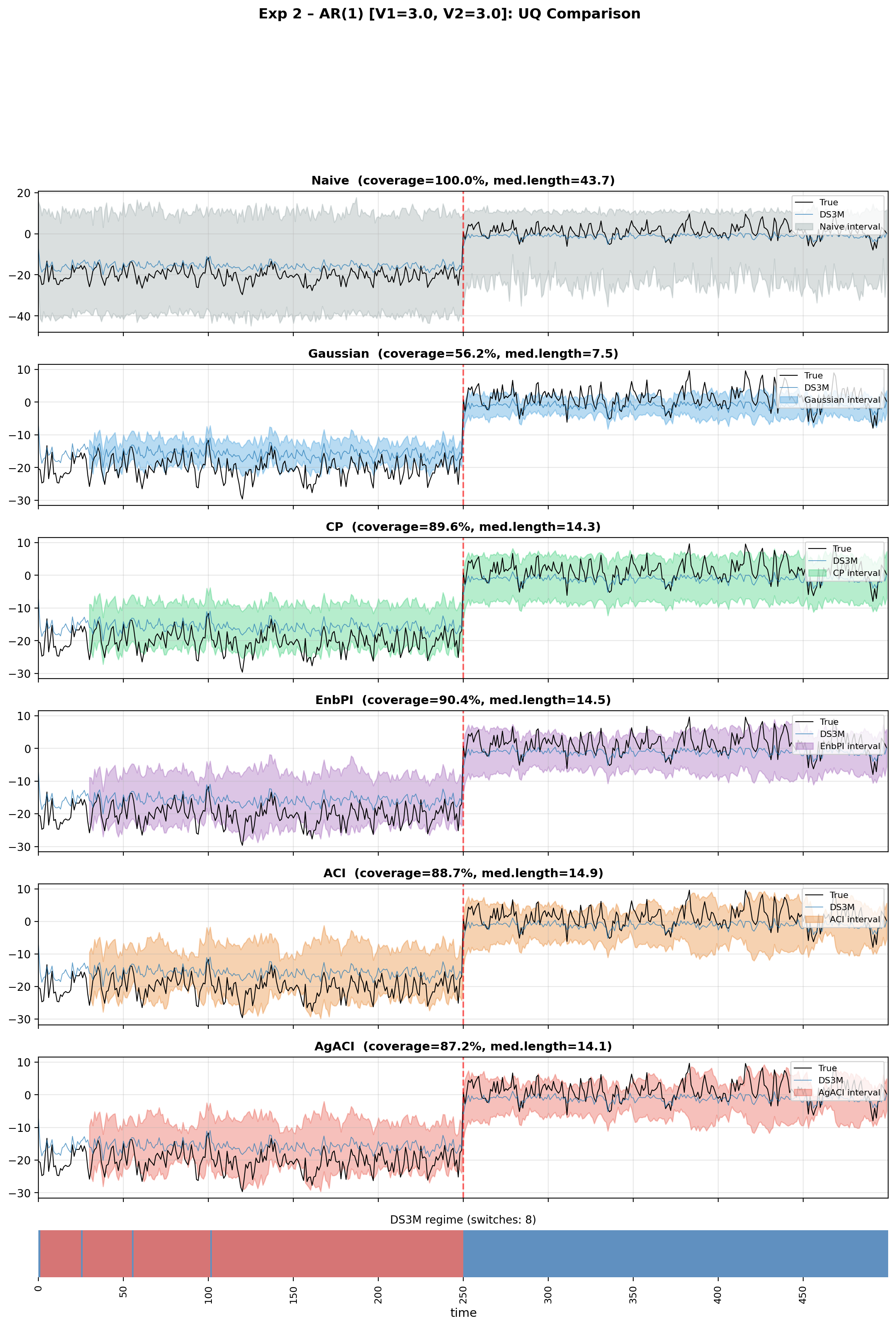}
\caption{Exp.~2 ($V_1{=}V_2{=}3.0$): Pure mean shift; AgACI achieves narrowest intervals.}
\label{fig:exp2_constant}
\end{figure}

Figures~\ref{fig:exp2_high_to_low} and~\ref{fig:exp2_constant} show two representative $(V_1, V_2)$ settings.

\textbf{High$\to$low variance ($V_1{=}1.0$, $V_2{=}0.5$).}
After the switch, the noise level drops and intervals should contract.
CP/EnbPI maintain $\sim$91\% coverage but carry excess width from the pre-switch regime (length 10.4--10.5).
ACI/AgACI adapt to the reduced variance, yielding narrower intervals (9.7--9.8) at $\sim$88\% coverage.
Gaussian intervals remain severely miscalibrated (5.2\% coverage).

\textbf{Constant variance ($V_1{=}V_2{=}3.0$).} This isolates the effect of a pure mean
shift without variance change. All conformal methods stay within a few points of the
target ($87.2$--$90.4\%$), but the larger noise level increases widths across the board
(CP $14.3$, EnbPI $14.5$, ACI $14.9$). AgACI still achieves the narrowest intervals
($14.1$) at $87.2\%$ coverage.

\begin{figure*}
\centering
\captionsetup[subfigure]{font=scriptsize,skip=1pt}

\begin{subfigure}[t]{0.48\textwidth}
  \centering
  \includegraphics[
    width=\linewidth,
    trim=0 8 0 8,
    clip
  ]{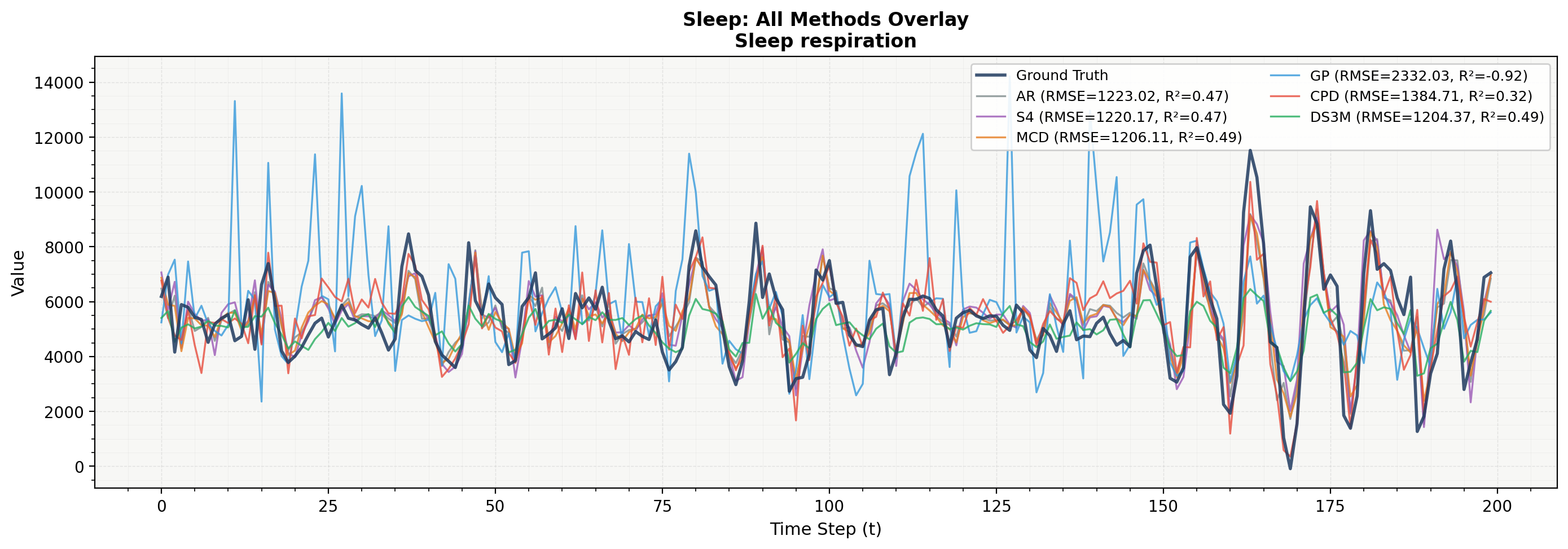}
  \caption{Sleep}
  \label{fig:overlay_sleep}
\end{subfigure}
\hfill
\begin{subfigure}[t]{0.48\textwidth}
  \centering
  \includegraphics[
    width=\linewidth,
    trim=0 8 0 8,
    clip
  ]{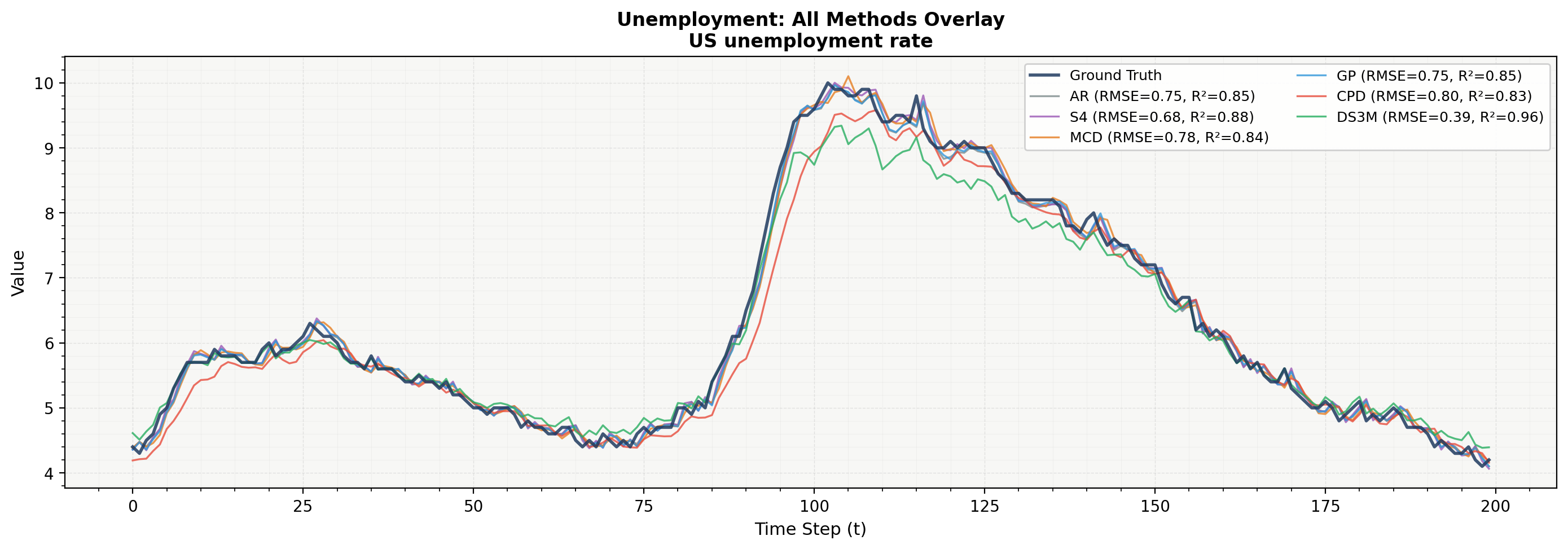}
  \caption{Unemployment}
  \label{fig:overlay_unemp}
\end{subfigure}

\vspace{3pt}

\begin{subfigure}[t]{0.48\textwidth}
  \centering
  \includegraphics[
    width=\linewidth,
    trim=0 8 0 8,
    clip
  ]{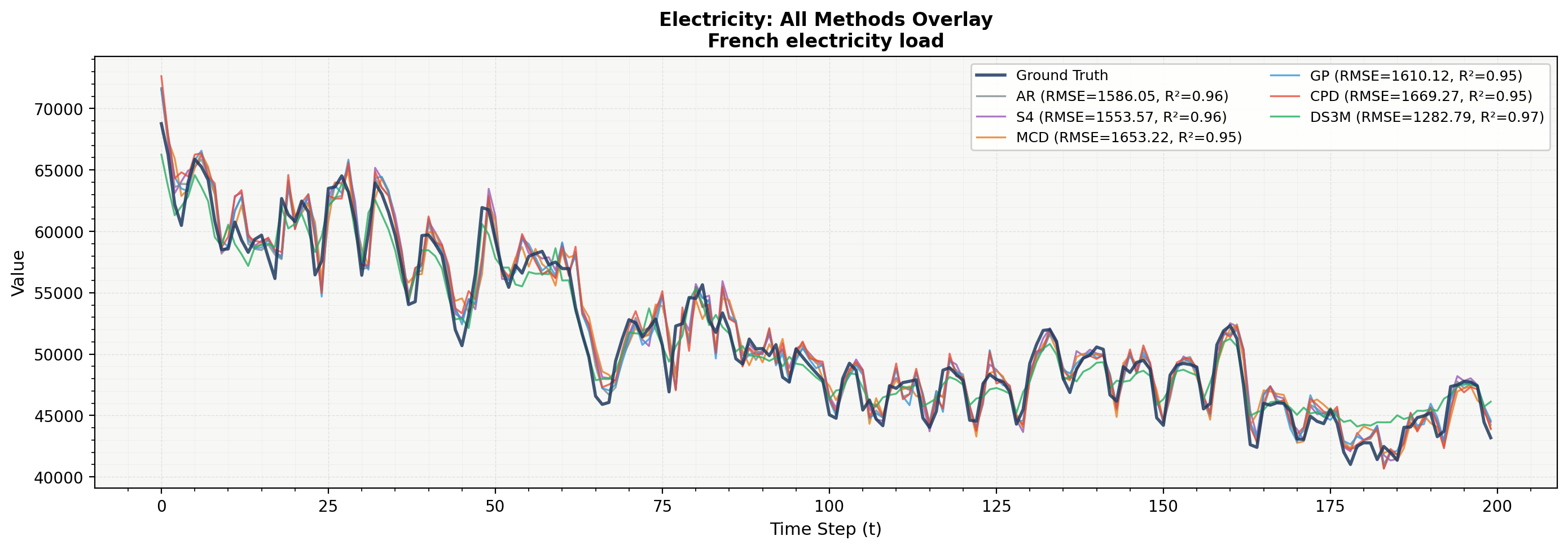}
  \caption{Electricity}
  \label{fig:overlay_elec}
\end{subfigure}
\hfill
\begin{subfigure}[t]{0.48\textwidth}
  \centering
  \includegraphics[
    width=\linewidth,
    trim=0 8 0 8,
    clip
  ]{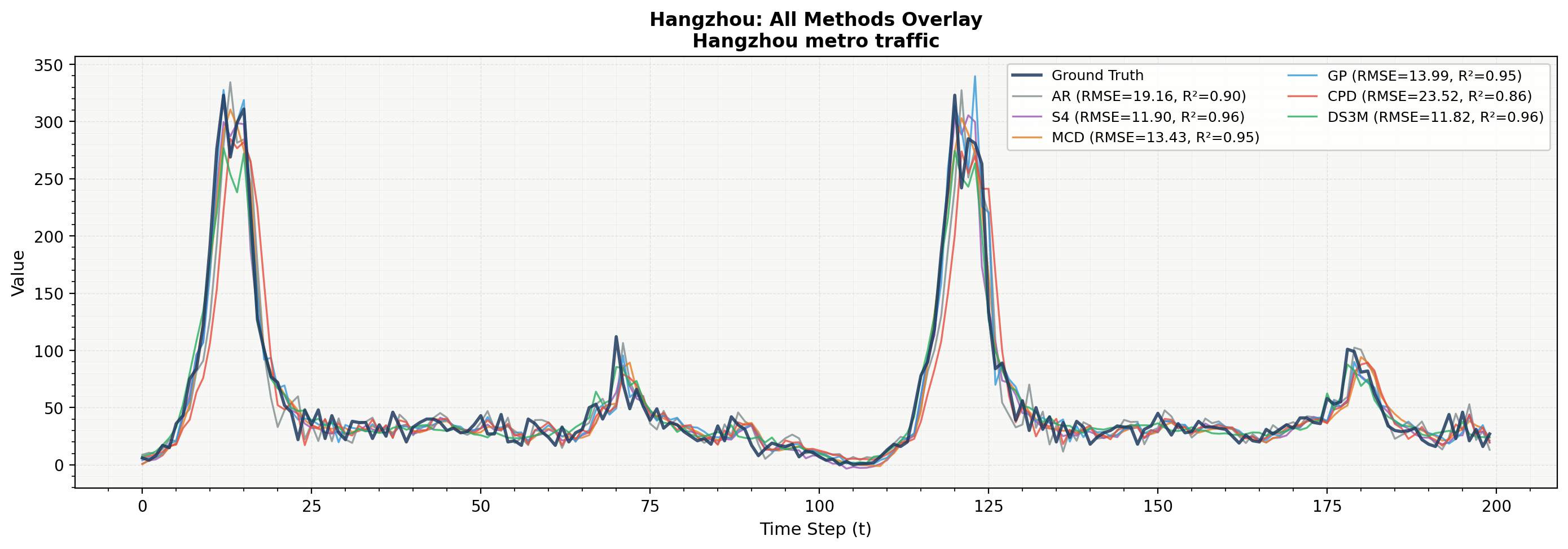}
  \caption{Hangzhou}
  \label{fig:overlay_hangzhou}
\end{subfigure}

\vspace{3pt}

\begin{subfigure}[t]{0.48\textwidth}
  \centering
  \includegraphics[
    width=\linewidth,
    trim=0 8 0 8,
    clip
  ]{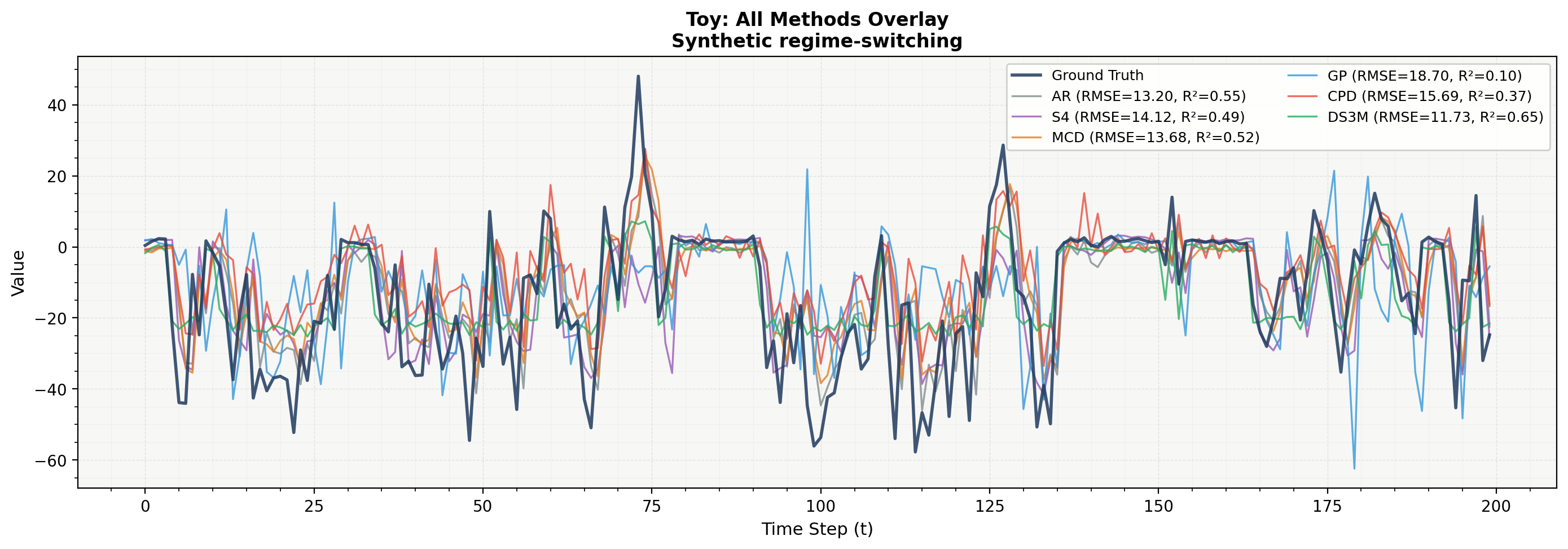}
  \caption{Toy}
  \label{fig:overlay_toy}
\end{subfigure}
\hfill

\caption{Forecasting overlays across datasets.}
\label{fig:overlay_task1_2x3}

\end{figure*}

\begin{figure}[p]
\centering
\includegraphics[width=0.95\columnwidth]{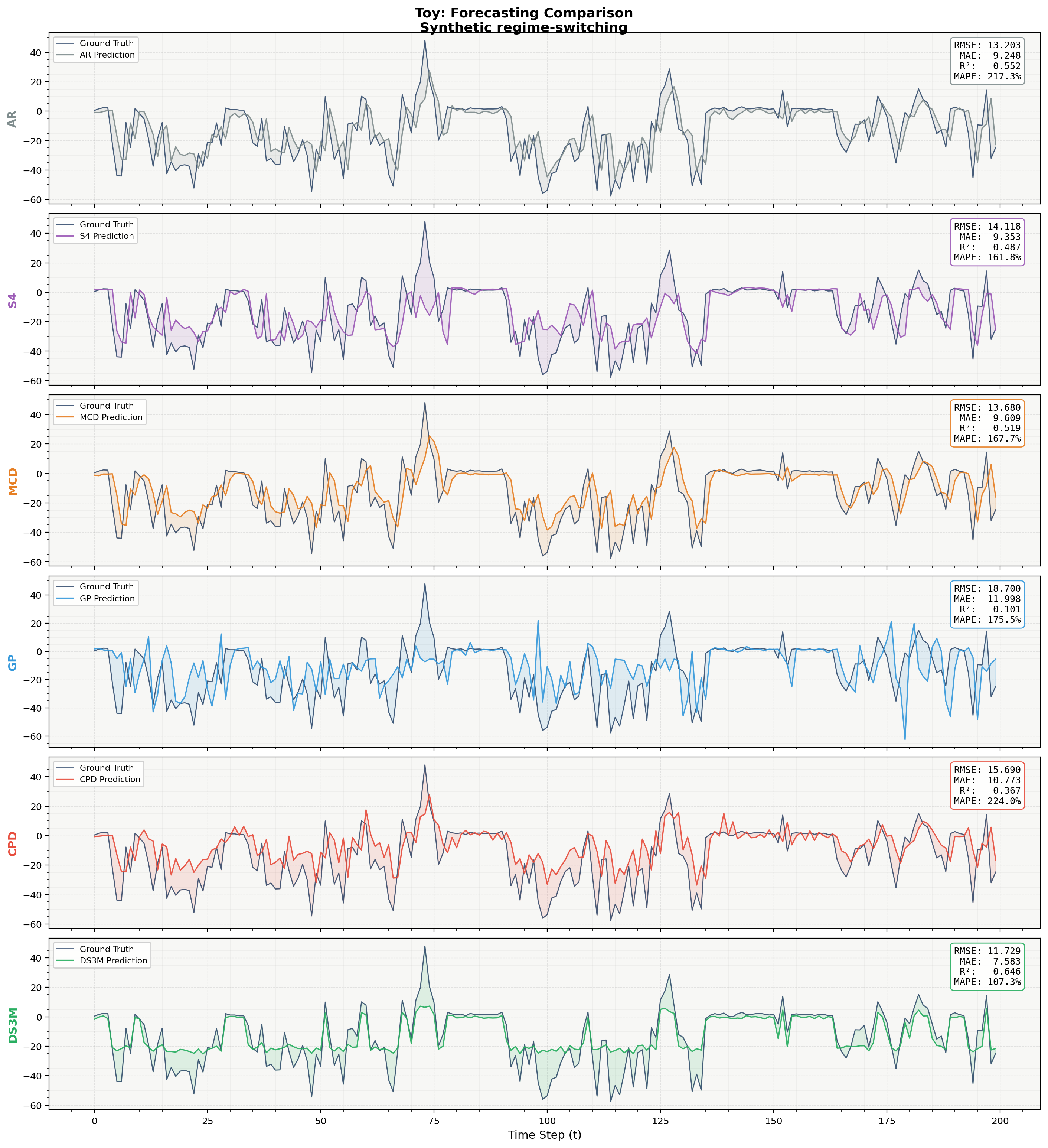}
\caption{Toy: Multi-method forecasting comparison.}
\label{fig:forecast_comp_toy}
\end{figure}

\begin{figure}[p]
\centering
\includegraphics[width=0.95\columnwidth]{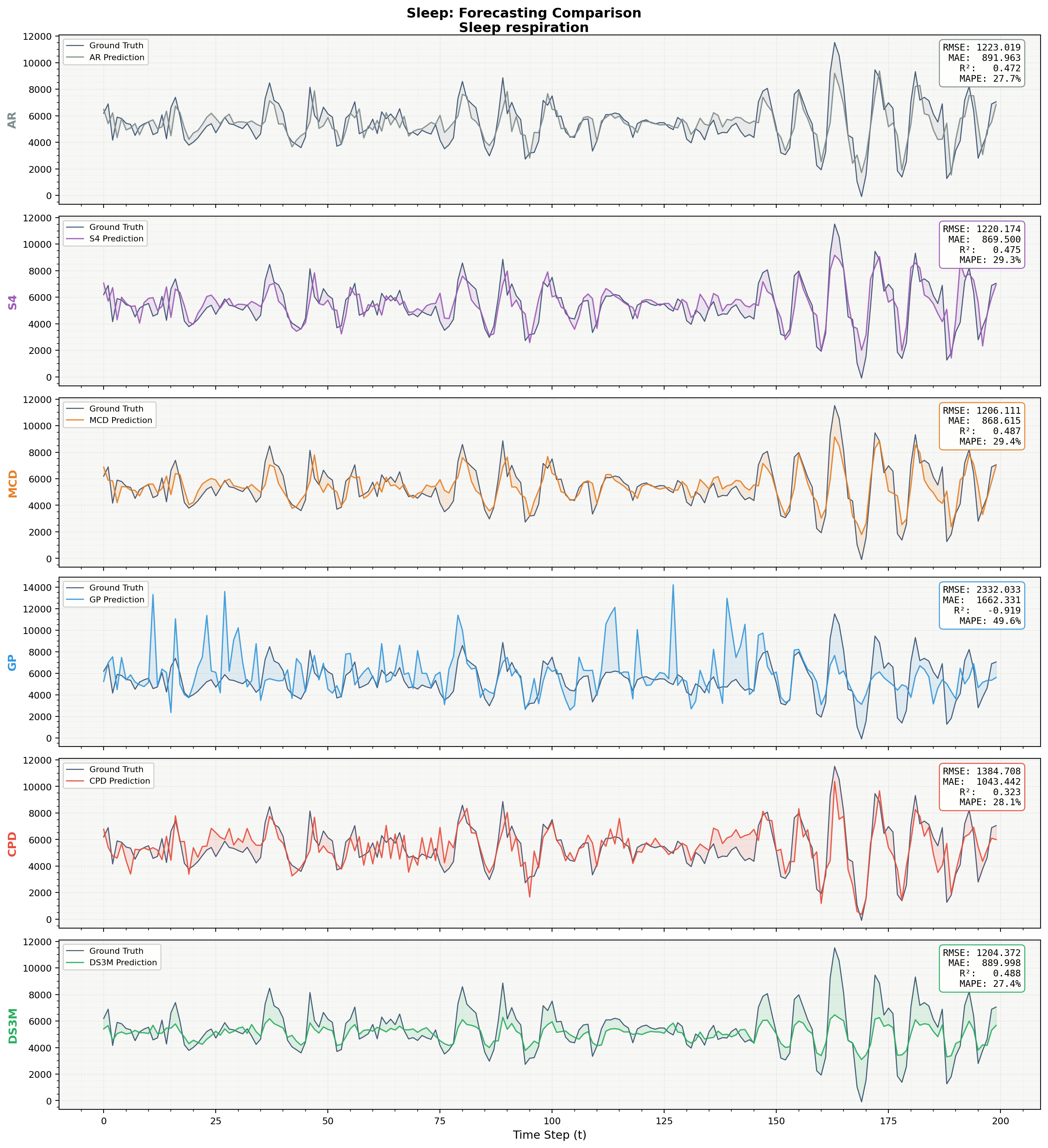}
\caption{Sleep: Multi-method forecasting comparison.}
\label{fig:forecast_comp_sleep}
\end{figure}

\begin{figure}[p]
\centering
\includegraphics[width=0.95\columnwidth]{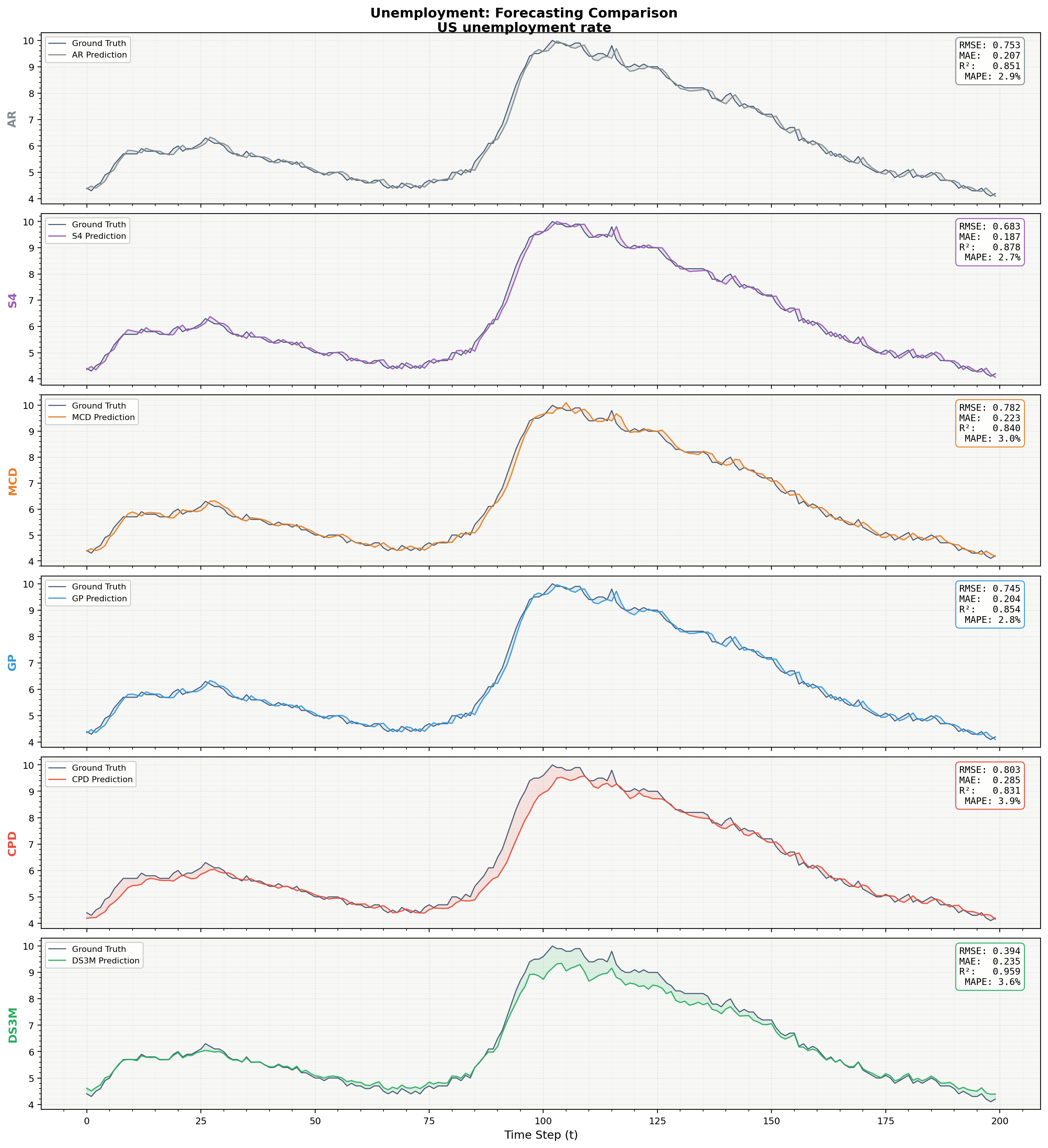}
\caption{Unemployment: Multi-method forecasting comparison.}
\label{fig:forecast_comp_unemp}
\end{figure}

\begin{figure}[p]
\centering
\includegraphics[width=0.95\columnwidth]{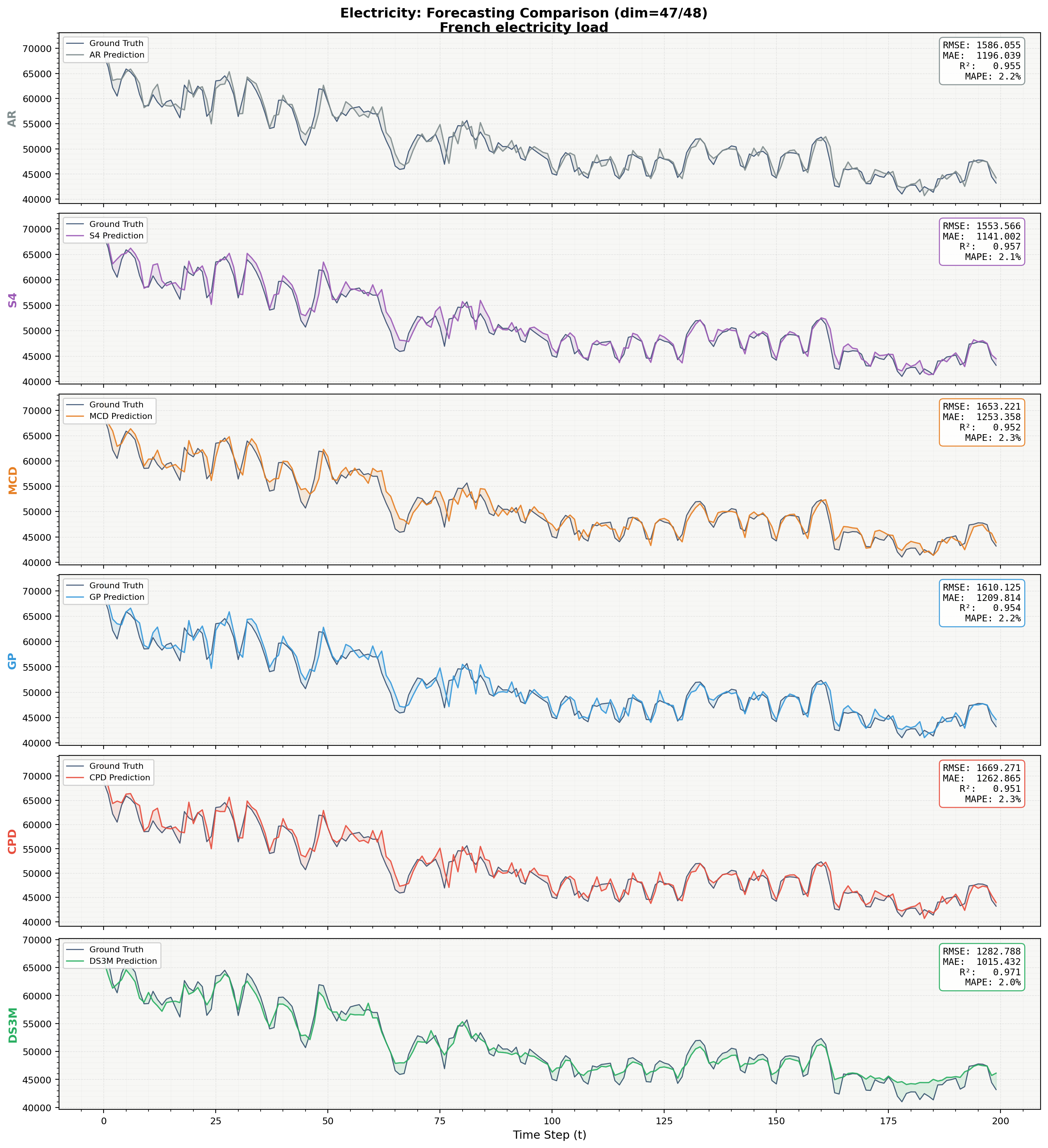}
\caption{Electricity: Multi-method forecasting comparison.}
\label{fig:forecast_comp_elec}
\end{figure}

\begin{figure}[p]
\centering
\includegraphics[width=0.95\columnwidth]{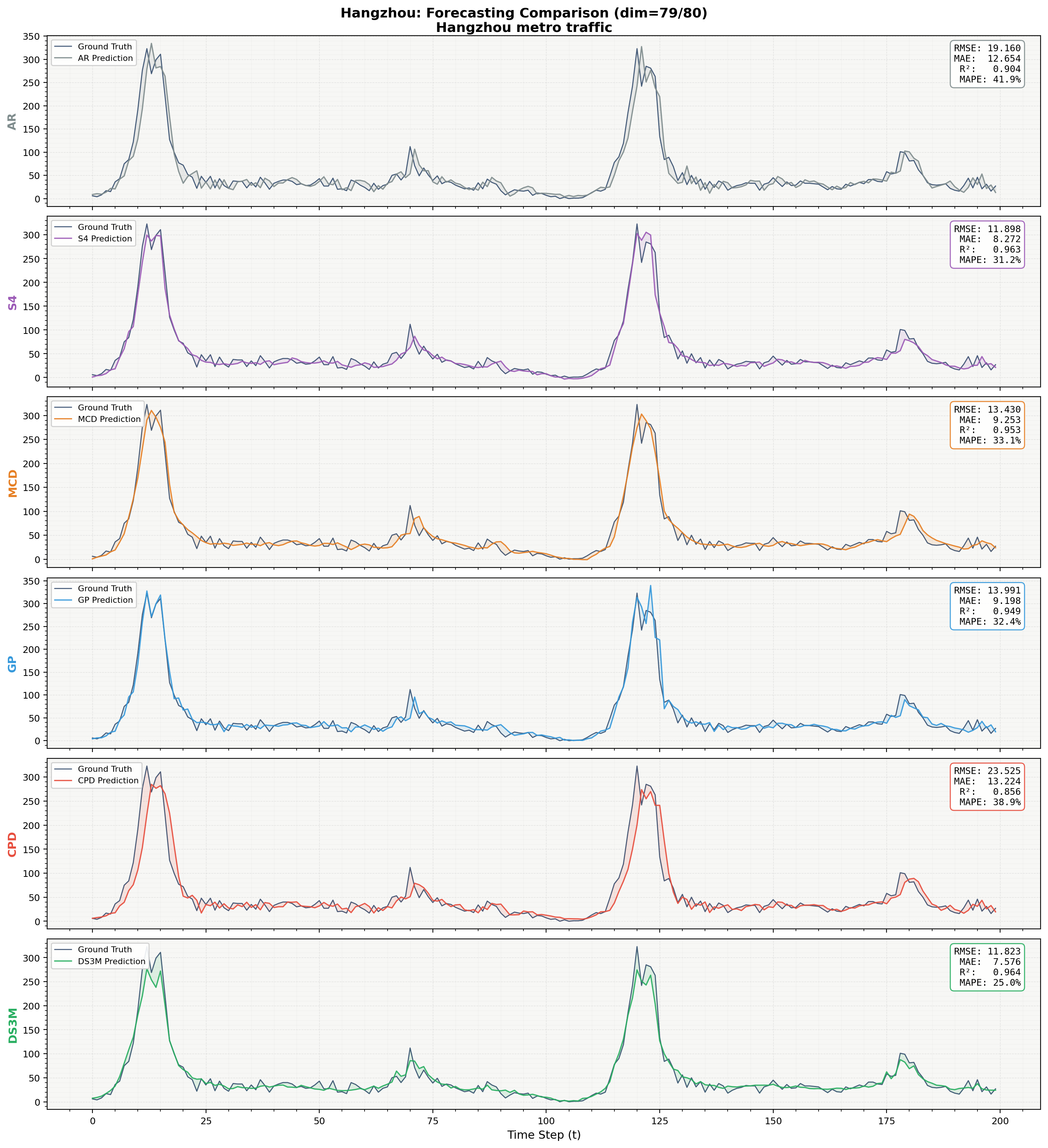}
\caption{Hangzhou: Multi-method forecasting comparison.}
\label{fig:forecast_comp_hangzhou}
\end{figure}

\end{document}